\documentclass[11pt,a4paper]{article}
\usepackage{etherwm-whitepaper}
\ifdefined\whitepapertablesloaded \fi
\let\whitepapertablesloaded\relax
\definecolor{ewgreen}{HTML}{660874}
\definecolor{ewgreenink}{HTML}{660874}
\definecolor{ewgreenpale}{HTML}{EFE4F2}
\definecolor{ewbaseline}{HTML}{B3A9BA}
\definecolor{ewgraypale}{HTML}{ECE9EE}
\definecolor{ewheader}{HTML}{F6F1F7}
\newcommand{\ewmodel}[1]{\textcolor{ewgreenink}{\textbf{#1}}}
\newcommand{\ewheadercell}[1]{\colorbox{ewheader}{\textbf{#1}}}
\newcommand{\ewbest}[1]{\colorbox{ewgreenpale}{\ewmodel{#1}}}
\newcommand{\ewbestbase}[1]{\colorbox{ewgraypale}{\textbf{#1}}}
\newcommand{\ewvalue}[1]{\textcolor{ewgreenink}{#1}}
\newcommand{\ewbar}[3]{\makebox[3.0em][l]{\textcolor{#2}{\rule[0.14ex]{#1em}{0.75ex}}}\hspace{0.15em}\makebox[3.15em][r]{#3}}

\begin{document}
\raggedbottom
\pagenumbering{arabic}
\newcommand{\etherwmfrontfigure}{}
\makewhitepapercover
\begin{abstract}
Adapting large video models to robot world modeling requires action following and interaction consistency to persist over minutes. We present EtherWM, which adapts 33B MiniMax-H3 through explicit transition prediction and learned flow correction. A lightweight Motion Tower forecasts latent state changes from visual history and execution trajectories. Transition disagreement with H3's clean-video estimate yields an analytic denoising correction with learned strength. Corrected flow matching jointly trains the Motion Tower, correction gate, and H3 adapters while keeping the backbone frozen. Shared short-term references, a long-term archive, and generated-prefix training sustain this process across autoregressive chunks. On 200 held-out DROID and AgiBot episodes covering 110 seconds, EtherWM reaches 20.2\,dB PSNR in the final 90--110-second window versus 17.6 for MiniWorld. Across 8,654 episodes, Trajectory Accuracy is 61.02 under cross-episode transfer versus 63.51 under matched pairing. On AgiBot G2, EtherWM achieves state-of-the-art single-view scores on both \textbf{WorldOracle-Core (81.79)} and \textbf{WorldOracle-Long (74.40)}. It also leads on five of seven WorldArena metrics. Real-robot candidate-trajectory reranking with the same $\pi_{0.5}$ policy improves success over MiniWorld by 25 percentage points on both cloth placement and tabletop cleanup.
\end{abstract}

\clearpage
\tableofcontents
\clearpage
\section{Introduction}
\label{sec:introduction}

The same upward gripper motion can lift a cup or leave it on the table, depending on whether a grasp has been established. During transport and release, the object's motion continues to depend on its interaction state. A pretrained video model's visual prior must therefore be adapted to the interaction history and execution trajectory. Over long rollouts, an incorrect transition becomes context for subsequent predictions. We target continuous minute-scale autoregressive prediction from an initial view and recorded execution trajectories, maintaining trajectory following, object identity, and coherent interactions without subsequent real-video resets.

Robot world models combine trajectory conditioning with memory to generate extended interactions~\cite{ctrlworld,rmwam,wallss}. Temporal latent increments provide an explicit representation of visual change: DeltaWorld learns action-conditioned increments~\cite{hou2026deltaworld}, and LaMo uses motion priors to guide video diffusion~\cite{lamo}. We ask how an action-conditioned transition forecast can guide a large video model throughout minute-scale, self-generated rollouts. Figure~\ref{fig:intro_comparison} summarizes our approach and its gains in prediction and robot execution.

\ifdefined\etherwmfrontfigure\else
\begin{figure*}[t]
 \centering
 \includegraphics[width=\textwidth]{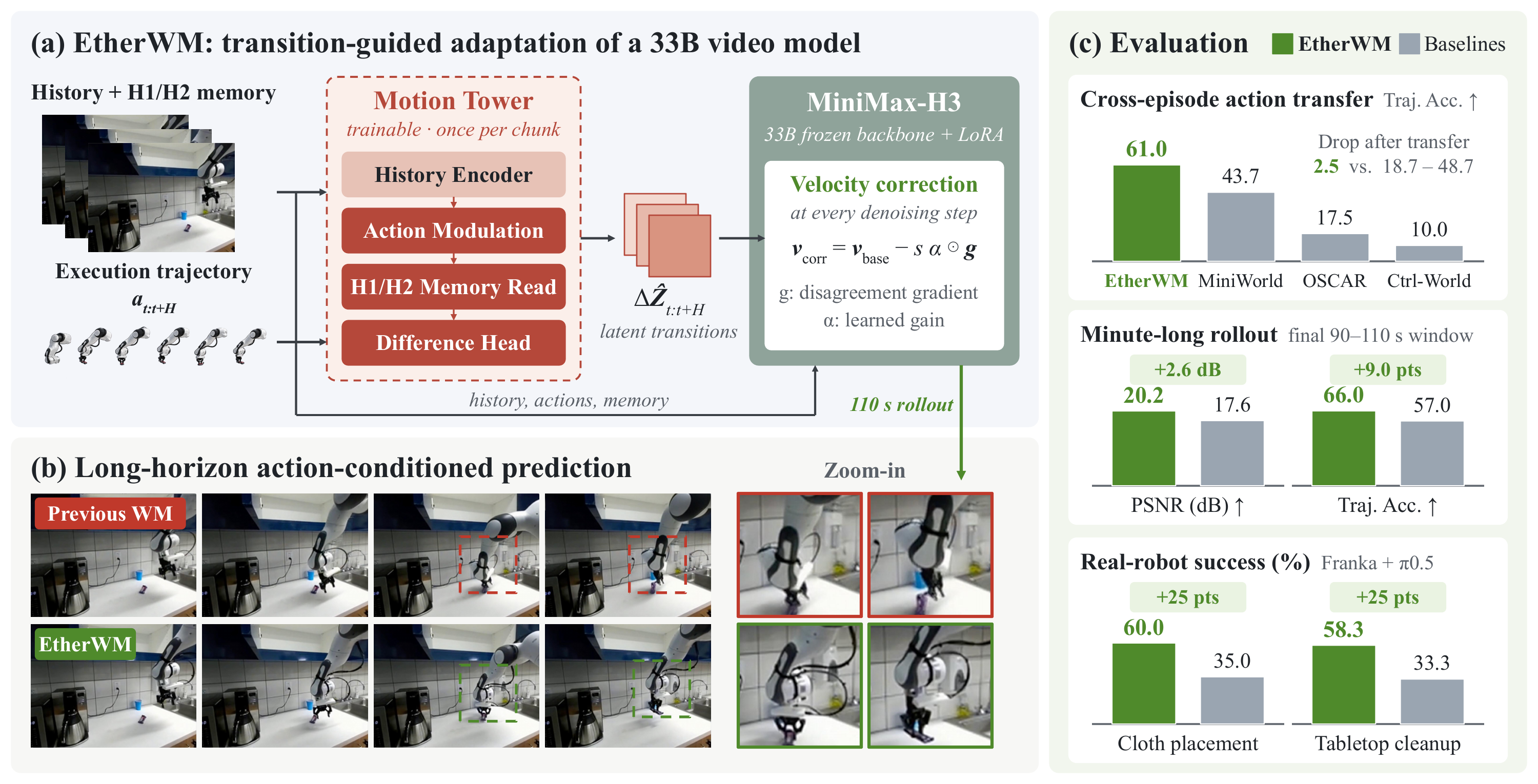}
 \caption{\textbf{EtherWM overview.} (a) Action-conditioned latent transitions guide the denoising velocity of frozen 33B H3 with trainable LoRA. (b) Long-horizon predictions and interaction close-ups. (c) Action transfer, final 90--110-second prediction, and Franka task success; the lower two blocks compare EtherWM with MiniWorld.}
 \label{fig:intro_comparison}
\end{figure*}
\fi

We introduce \textbf{EtherWM}, an asymmetric two-tower framework that adapts MiniMax-H3~\cite{minimaxh3} to \textbf{minute-scale robot video prediction}. A lightweight Motion Tower forecasts action-conditioned latent increments; their disagreement with H3's clean estimate directly corrects its denoising velocity. Corrected flow matching jointly trains the Motion Tower, correction gate, and H3's LoRA~\cite{hu2022lora} and conditioning adapters, while freezing the 33B backbone. Shared short-term references (H1), a bounded long-term archive (H2), and generated-prefix training~\cite{self_forcing,bardhan2026persistent,wallss} maintain this prediction--correction loop as generated chunks become history.

Our contributions are threefold:
\begin{itemize}
    \item \textbf{Transition-guided generation.} An asymmetric two-tower framework predicts action-conditioned latent changes and turns their disagreement with H3's clean-video estimate into an explicit denoising-velocity correction.
    \item \textbf{Joint correction learning.} An analytic gradient and learned gain couple transition prediction to corrected flow matching, jointly training MT and H3 adapters while freezing the 33B backbone and reusing one generator forward pass.
    \item \textbf{Minute-scale continuous prediction.} Shared H1/H2 context and generated-prefix training sustain the prediction--correction loop across chunks. Complete 110-second comparisons evaluate how action following and visual consistency evolve throughout the rollout.
\end{itemize}

\section{Related Work}
\label{sec:related_work}

\subsection{Robot World Models}
Action-conditioned video models predict visual futures from robot trajectories. Ctrl-World combines frame-level action conditioning, multi-view prediction, and pose-conditioned memory retrieval~\cite{ctrlworld}. SolarWM adapts pretrained video backbones while preserving their native representations and objectives~\cite{solarwm}. Explicit transition models further structure the relationship between motion and scene evolution. DeltaWorld predicts action-conditioned latent increments with interaction-aware latent alignment~\cite{hou2026deltaworld}. Robot-Factored World Models expose controller-derived nominal trajectories, rendered robot geometry, and depth cues to the video generator~\cite{kim2026robotfactored}.

EtherWM adapts MiniMax-H3~\cite{minimaxh3} to recorded execution trajectories through LoRA~\cite{hu2022lora} and trainable conditioning modules. Its Motion Tower supplies a transition forecast before sampling begins; a learned-strength gradient correction connects that forecast to H3 at every denoising step. This coupling makes transition prediction a component of the video-generation process.

\subsection{Motion Priors and Generative Guidance}
Flow matching learns a vector field between noise and data~\cite{lipman2023flowmatching}; its clean-data estimate provides an interface for latent-space constraints. LaMo learns a spatial motion predictor from ground-truth latent differences~\cite{lamo}. Backbone training supervises spatially averaged motion drift. During sampling, the frozen predictor reads the current clean-video estimate and supplies a motion-consistency gradient with prescribed guidance strength.

EtherWM forecasts changes once per continuation chunk from the causal visual prefix, recorded execution trajectory, and H1/H2 memory. Holding this forecast fixed gives an analytic gradient of its disagreement with H3's implied temporal differences. The correction operates during training and sampling: the corrected flow objective learns its strength and optimizes the Motion Tower, memory readers, and H3's trainable adapters. This connects history-derived transition prediction to the video-generation vector field.

\subsection{Memory and Long-Horizon Rollout}
Long-horizon prediction couples historical context with training on accumulated model outputs. WALL-SS combines recent and compressed distant memory with scale-wise dream forcing and on-policy alignment~\cite{wallss}. RM-WAM learns context-dependent utility for recent-state and event memories through counterfactual access~\cite{rmwam}. Mem-World also studies memory-augmented, action-conditioned world modeling~\cite{memworld}. Self Forcing trains on autoregressively generated context using video-level supervision and gradient truncation~\cite{self_forcing}. Persistent Robot World Models optimizes robot-video rollouts through reward-contrasted denoising of candidate continuations from a common state~\cite{bardhan2026persistent}.

EtherWM shares dense recent history and the H1/H2 banks between transition prediction and video generation. Completed chunks update this context, while generated-prefix training exposes the Motion Tower, correction gate, and H3 adapters to accumulated predictions. Historical evidence determines the transition forecast, the forecast guides sampling, and each sampled chunk supplies context for the next prediction.

\section{Method}
\label{sec:method}
\begin{figure*}[t]
 \centering
 \includegraphics[width=0.88\textwidth]{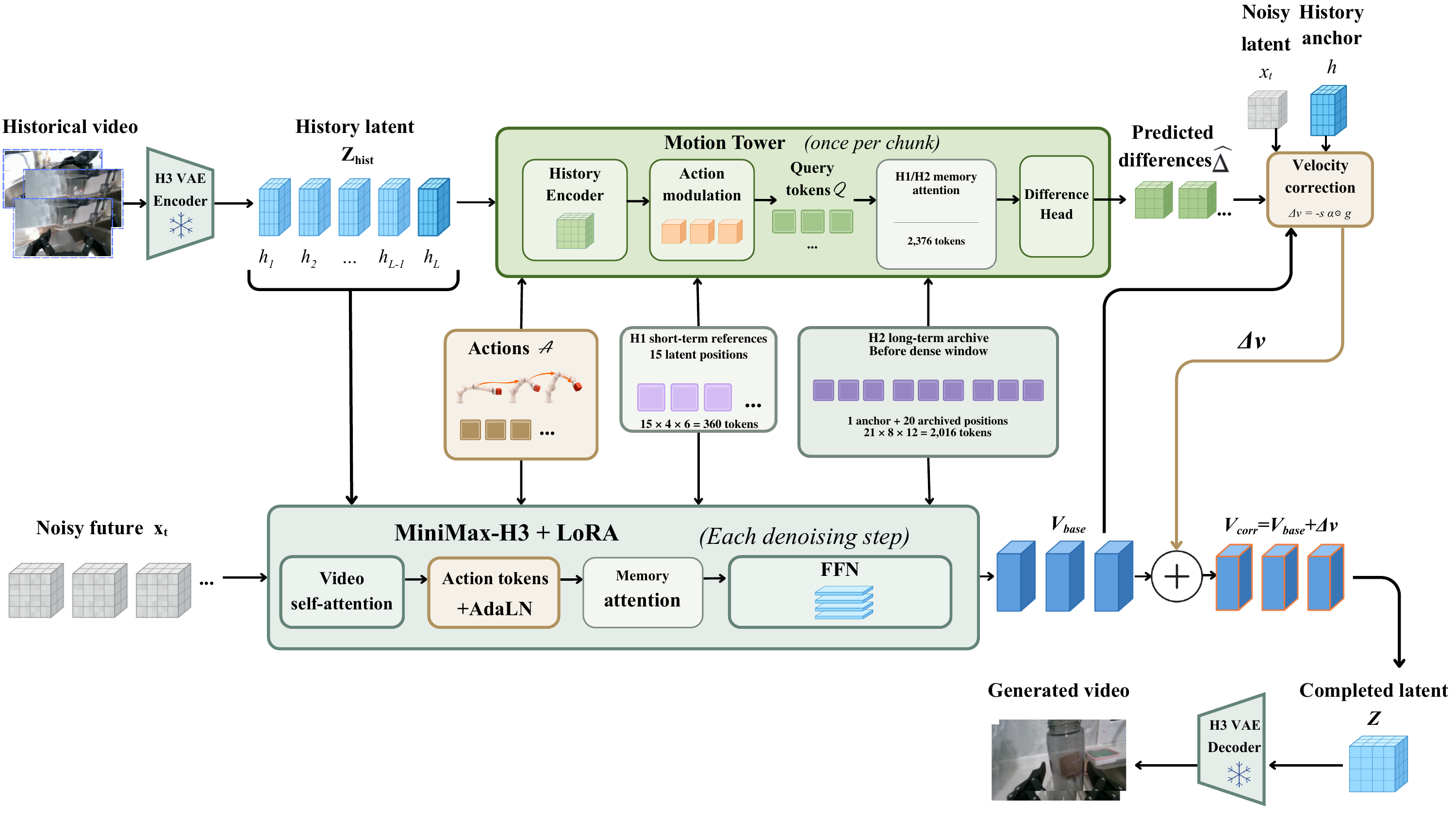}
 \caption{\textbf{EtherWM overview.} Once per continuation chunk, the Motion Tower predicts latent increments from history, execution trajectories, and H1/H2 memory. At each denoising step, disagreement with H3's transitions yields a velocity correction with learned strength. Completed chunks refresh recent H1 references and the H2 archive preceding dense history.}
 \label{fig:framework}
\end{figure*}

EtherWM adapts MiniMax-H3 to minute-scale robot prediction by coupling transition forecasts with denoising (Fig.~\ref{fig:framework}). The Motion Tower forecasts latent changes once per chunk; an analytic correction with learned strength guides each H3 denoising step. Jointly trained H3 adapters and shared H1/H2 context sustain this process across autoregressive chunks.

\subsection{Trajectory-Conditioned Video Prediction}
\label{sec:formulation}
Given an initial image and recorded execution trajectories, we target minute-scale autoregressive prediction with MiniMax-H3~\cite{minimaxh3}. Its frozen H3-VisualVAE uses 24 channels with spatial compression by 16 and native temporal compression by 4. We preserve its native chunk boundaries and the transformer's $1\times2\times2$ patchification. A standard target chunk contains $K=5$ latent time positions aligned with 17 execution states; a tail chunk contains $K=2$ latent positions aligned with five valid states.

For chunk $j$, $H_j$ encodes recent completed video chunks; $A_j$ denotes the execution trajectory aligned with the target chunk, and $\mathcal M_j^S,\mathcal M_j^L$ denote the H1 and H2 banks (Sec.~\ref{sec:memory_rollout}). With $h_j$ the last latent in $H_j$, the target is
\begin{equation}
 Z_j=(z_{j,1},\ldots,z_{j,K}),\qquad
 z_{j,k}\in\mathbb R^{24\times H_z\times W_z}.
\end{equation}
Each $z_{j,k}$ is a spatial latent feature map at one temporal position; $(H_z,W_z)$ is the VAE spatial grid at the chosen video resolution. H3 retains initial-image, text, and view conditions. We omit the chunk index below.

\subsection{Explicit Action-Conditioned State Transitions}
\label{sec:motion_tower}
The Motion Tower (MT) predicts $K$ latent increment fields once per continuation chunk from recent history $H$, the recorded trajectory $A$, and both memory banks $\mathcal M^S$ and $\mathcal M^L$. Its \emph{History Encoder} pools dense history to an $8\times10$ grid; spatiotemporal convolutions summarize the final state, recent change, and temporal mean. Independent projections encode ordered native action groups. \emph{Action modulation} forms future queries $Q$, which read H1/H2 tokens through memory attention. A \emph{Difference Head} upsamples and refines each forecast using the final history state and recent difference. The forecast remains fixed while H3 denoises the chunk.

We supervise the forecast $\widehat\Delta=\mathrm{MT}_\phi(H,A,\mathcal M^S,\mathcal M^L)$ through anchored temporal differences:
\begin{equation}
 \begin{aligned}
 \mathcal D_h(Y)&=(y_1-h,\;y_2-y_1,\ldots,y_K-y_{K-1}),\\
 \Delta^*&=\mathcal D_h(Z^*).
 \end{aligned}
 \label{eq:delta_target}
\end{equation}
We average Smooth-$L_1$ over valid latent elements:
\begin{equation}
 \mathcal L_\Delta
 =\operatorname{mean}_{\rm valid}\!\left[\rho\!\left(\widehat\Delta-\Delta^*\right)\right].
 \label{eq:delta_loss}
\end{equation}
The predicted state is $\widehat z_k=h+\sum_{i=1}^{k}\widehat\Delta_i$. This objective directly supervises the transition forecast; the separate flow objective trains H3 to realize video consistent with that forecast.

\subsection{Learnable Gradient Correction}
\label{sec:correction}
For ground-truth latents $Z^*$ and Gaussian noise $\epsilon\sim\mathcal N(0,I)$, H3 uses the dataward flow convention~\cite{minimaxh3,lipman2023flowmatching}:
\begin{equation}
 x_t=tZ^*+(1-t)\epsilon,\qquad v^*=Z^*-\epsilon.
\end{equation}
H3 uses packed action tokens and temporally aligned adaptive layer normalization. Writing $\theta_0$ for frozen backbone weights and $\eta$ for trainable adapters, its base velocity is $v_{\rm base}=f_{\theta_0,\eta}(x_t,t,H,A,\mathcal M^S,\mathcal M^L)$. With $s=1-t$, the clean estimate is
\begin{equation}
 W=x_t+s v_{\rm base}.
 \label{eq:clean_estimate}
\end{equation}
Transition disagreement defines
\begin{align}
 r&=\mathcal D_h(W)-\widehat\Delta,\qquad
 E=\tfrac12\|r\|_2^2,
 \label{eq:motion_energy}\\
 g&=\nabla_W E=(r_1-r_2,\ldots,r_{K-1}-r_K,r_K).
 \label{eq:analytic_gradient}
\end{align}
Since $\nabla_{v_{\rm base}}E=s g$, the \emph{Velocity Correction} block produces $\Delta v=-s\alpha_\psi\odot g$:
\begin{equation}
 \boxed{v_{\rm corr}=v_{\rm base}+\Delta v.}
 \label{eq:velocity_correction}
\end{equation}
This yields $W_{\rm corr}=W-s^2\alpha_\psi\odot g$. A small 3D convolutional gate predicts $\alpha_\psi=\alpha_{\max}\tanh G_\psi(U)$, where $U$ contains channelwise residual RMS, the mean absolute transition magnitudes of H3 and MT, and $s$. The gain has shape $1\times K\times H_z\times W_z$ per sample and broadcasts across channels. Its final layer is zero-initialized.

Correction acts on the unpatchified target-video velocity. The native sampler sets $t_i=1-\sigma_i$ and $x_{i+1}=x_i+(\sigma_i-\sigma_{i+1})v_{\rm corr}$ on a decreasing noise grid. The analytic temporal-difference gradient requires no additional H3 forward pass or inference backpropagation.

\subsection{Dual-Horizon Memory and Autoregressive Rollout}
\label{sec:memory_rollout}
Dense history $H_j$ contains up to five recent completed chunks. Both towers also read short-term references $\mathcal M_j^S$ (H1) and a long-term archive $\mathcal M_j^L$ (H2).

\paragraph{Short-term references (H1).}
We pool the latest 15 completed latent positions to a $4\times6$ grid each, yielding up to 360 tokens. H1 provides direct access to recent interaction details alongside the dense-history encoding.

\paragraph{Long-term archive (H2).}
H2 draws from completed chunks strictly before the dense window and retains the initial observed anchor. It keeps up to 20 archived positions: when more are available, we select the oldest, seven uniformly spaced intermediate positions, and the twelve latest positions within the archive. Each uses an $8\times12$ grid, giving up to 2,016 tokens including the anchor. Both banks project pooled 24-channel latents to width 256, with time, spatial, and aligned execution-state embeddings and validity masks. H2 additionally identifies the observed anchor.

\paragraph{Memory reads and updates.}
MT queries both banks once per continuation chunk. H3 reads them through four-head memory attention at every fifth transformer block, with zero-initialized output projections and bounded residual gates. The banks stay fixed during denoising. The completed chunk is appended to prefix $P_j$, and context is rebuilt:
\begin{equation}
 (H_{j+1},\mathcal M^S_{j+1},\mathcal M^L_{j+1})
 =\mathcal U(P_{j+1},z_{\rm anc}),
\end{equation}
where $P_{j+1}$ stores completed latents and aligned trajectory metadata, and $z_{\rm anc}$ is the initial-image latent. Temporal selection follows fixed rules; encoders and readers learn from current-target losses. Generated-prefix training supplies detached sampled history. Only completed history enters the banks, and unused positions are masked. The first chunk uses native H3 generation; transition correction starts with the next chunk. Sec.~\ref{sec:supp_rollout_algorithm} details context construction.

\subsection{Joint Optimization}
\label{sec:training}
We train MT, the correction gate, and H3 LoRA and action/view adapters while keeping the pretrained 33B backbone, H3-VisualVAE, and text encoder frozen. H1/H2 use fixed token budgets and temporal selection rules; their trainable encoders and readers learn through the current-target transition and flow objectives.

After warming up MT with $\mathcal L_\Delta$, we enable correction and jointly optimize
\begin{equation}
 \begin{split}
 \mathcal L={}&(1-\beta)\mathcal L_{\rm base}
 +\beta\mathcal L_{\rm corr}\\
 &+\lambda_\Delta\mathcal L_\Delta
 +\lambda_r\mathcal L_{\rm reg}.
 \end{split}
\end{equation}
Here $\mathcal L_{\rm base}$ and $\mathcal L_{\rm corr}$ compare the respective velocities with $v^*$ using the same valid-element mask and mean normalization; $\mathcal L_{\rm reg}=\operatorname{MSE}(v_{\rm corr},v_{\rm base})$. Corrected-flow gradients pass through the correction to MT, the gate, and H3 adapters, linking transition forecasts to the video prediction objective. Both flow losses reuse one generator forward pass. Training and sampling use the scheduler's effective time, with correction arithmetic in FP32.

\section{Experiments}
\label{sec:experiments}

\subsection{Experimental Setup}
\label{sec:experimental_setup}

\paragraph{Datasets.}
We train on DROID 1.0.1~\cite{khazatsky2024droid} and AgiBot World Beta~\cite{bu2025agibot_iros}, using a 7:2:1 train/validation/test split. The held-out episodes cover single- and dual-arm manipulation. Given an initial view and the recorded robot execution trajectory, EtherWM predicts the video autoregressively. We fine-tune the resulting checkpoint on RoboTwin 2.0 for the WorldArena evaluation.

\paragraph{H3 backbone and inputs.}
We keep the pretrained MiniMax-H3~\cite{minimaxh3}, H3-VisualVAE, and text encoder frozen and adapt H3 through LoRA~\cite{hu2022lora} and trainable action and view conditioning. We sample videos at 15 FPS and resize them to $480\times640$ (height $\times$ width). H3-VisualVAE produces latent positions of shape $24\times30\times40$ (channels $\times$ height $\times$ width). We align 100-dimensional robot execution states, with validity masks and 18-dimensional relative $\mathrm{SE}(3)$ features, to the video timeline. A native target chunk contains five latent positions aligned with 17 execution states. The tail contains two latent positions aligned with five valid states.

\paragraph{Training.}
We initialize from an action-conditioned H3 checkpoint, warm up the Motion Tower for 1,000 steps, and then train jointly for 20,000 steps. Joint training uses generated prefixes and increases the maximum dense history from one to three to five chunks. The H1 and H2 banks supply up to 360 and 2,016 tokens, respectively (Sec.~\ref{sec:memory_rollout}). We use AdamW with FP32 master weights and learning rates of $2\times10^{-6}$ for LoRA and view conditioning, $5\times10^{-6}$ for action conditioning and the memory projections, and $10^{-4}$ for the Motion Tower and correction gate. Training uses 32 A800 GPUs with 80\,GB per GPU, sequence parallelism of two, and an effective batch size of 16.

\paragraph{Inference and evaluation.}
We use H3's native 32-step Euler sampler with noise-schedule shift 12 and guidance scale 1.0. DROID and AgiBot provide the held-out episodes for long-horizon prediction, action transfer, and component ablations. We use RoboTwin 2.0 for the WorldArena evaluation.

\paragraph{Trajectory Accuracy.}
Following WorldArena~\cite{shang2026worldarena}, we extract image-normalized 2D gripper tracks from SAM~3 bounding-box centers and interpolate missing detections. The evaluator selects the valid reference track with the largest spatial extent and measures the mean Euclidean distance $d$ along the FastDTW alignment path. It normalizes $1/d$ using the fixed range $[0,40.8540]$, clips to $[0,1]$, and reports the mean score on a 0--100 scale. Predicted tracks with more than 90\% missing detections receive zero.

\subsection{Implementation and Evaluation Details}
\label{sec:supp_implementation}

\par\smallskip\noindent
\begin{minipage}{\linewidth}
\centering
\captionof{table}{\textbf{Additional training and memory settings.} These values complement the architecture, parameter-group learning rates, and inference settings in Sec.~\ref{sec:experimental_setup}. History ranges use joint-training step indices.}
\label{tab:supp_implementation}
\small
\setlength{\tabcolsep}{5pt}
\renewcommand{\arraystretch}{1.15}
\begin{tabular*}{\linewidth}{@{\extracolsep{\fill}}p{0.36\linewidth}p{0.60\linewidth}@{}}
\toprule
Setting & Value \\
\midrule
\multicolumn{2}{@{}l@{}}{\ewheadercell{\textcolor{ewgreenink}{Correction, losses, and memory selection}}} \\
Correction-gain bound & $\alpha_{\max}=0.1$ \\
Flow-loss mixing weight & $\beta=0.5$ \\
Transition-loss weight & $\lambda_\Delta=1.0$ \\
Correction regularization weight & $\lambda_r=10^{-3}$ \\
Smooth-$L_1$ transition point & $1.0$ \\
H1 selection & Latest 15 completed latent positions; $15\times4\times6=360$ tokens \\
H2 selection & Initial anchor and up to 20 pre-dense archive positions; 2,016 tokens \\
\midrule
\multicolumn{2}{@{}l@{}}{\ewheadercell{\textcolor{ewgreenink}{Optimization}}} \\
AdamW coefficients & $(\beta_1,\beta_2)=(0.9,0.95)$; $\epsilon=10^{-8}$ \\
Weight decay & $0.01$ \\
Gradient-norm clipping & $1.0$ \\
Training-stage lengths & 1,000 MT-preheating steps; 20,000 joint-training steps \\
Learning-rate warm-up & 100 steps in MT preheating; 200 steps in joint training \\
After learning-rate warm-up & Constant learning rates within each stage \\
\midrule
\multicolumn{2}{@{}l@{}}{\ewheadercell{\textcolor{ewgreenink}{Dense-history curriculum}}} \\
Joint steps 1--4,000 & At most one completed chunk \\
Joint steps 4,001--8,000 & At most three completed chunks \\
Joint steps 8,001--20,000 & At most five completed chunks \\
\bottomrule
\end{tabular*}
\end{minipage}\par\smallskip

The joint-training counter starts after the 1,000-step MT-preheating stage, so joint steps 1--20,000 correspond to overall training steps 1,001--21,000. Learning-rate warm-up is counted within each stage; the parameter-group rates then remain constant. With $\beta=0.5$, the base and corrected flow losses have equal weight in the joint objective of Sec.~\ref{sec:training}.

At target chunk $j$, let $d_j$ be the allowed dense-history length from the schedule above (five at inference), and let $b_j=\max(0,j-d_j)$. Dense context contains completed chunks $b_j,\ldots,j-1$, while the H2 archive contains positions from chunks $0,\ldots,b_j-1$. H1 takes the latest 15 latent positions from the completed prefix. If fewer are available, it uses all of them and masks the remaining slots.

For an archive with at most 20 positions, H2 retains all positions. Otherwise, it keeps the oldest position, twelve consecutive positions at the archive's end, and seven uniformly spaced positions from the intervening range, using rounded linspace indices. The observed anchor occupies an additional slot. Thus H2's recent positions precede the dense window. The two banks expose at most 2,376 tokens per read. Their encoders add historical execution-state tags from the supplied trajectory, with validity masks; these tags are aligned to the selected latent times. Generated prefixes and detached history follow Sec.~\ref{sec:memory_rollout}.

Matched prediction and action transfer use 8,654 held-out episodes. Component and correction ablations share 500 episodes, 250 per dataset. To measure changes over time, the long-rollout analysis uses 200 episodes with references covering at least 110 seconds, 100 per dataset, and reports window-wise PSNR, LPIPS, and Trajectory Accuracy over the first 110 seconds. Window-wise Trajectory Accuracy is not averaged into a full-rollout score. The correction study has a separate validation subset of 100 episodes, 50 per dataset; the fixed-strength variant uses the preset $\alpha_0=0.05$.

\subsubsection{Long-Horizon Generation Algorithm}
\label{sec:supp_rollout_algorithm}

Algorithm~\ref{alg:long_horizon_generation} specifies the order of transition prediction, corrected sampling, and memory updates. The Motion Tower predicts once per continuation chunk. H3 and the correction gate run at each denoising step, reading the same completed-history and memory snapshot throughout that chunk.

\begin{algorithm}[H]
\caption{EtherWM long-horizon generation}
\label{alg:long_horizon_generation}
\small
\begin{algorithmic}[1]
\Require Initial image $I_0$; native image, text, and view conditions $C$; trained EtherWM modules
\Require Native-aligned trajectory chunks $\{(A_j,K_j,m_j)\}_{j=0}^{J-1}$, with valid lengths $K_j$ and masks $m_j$
\Require Native decreasing noise grid $\sigma_0>\cdots>\sigma_N=0$; $N=32$, shift $12$, guidance scale $1.0$
\Ensure Generated video $\widehat V$
\State $\widehat Z_0\gets\Call{NativeH3}{I_0,A_0,K_0,m_0,C}$ \Comment{First chunk; no transition correction}
\State $z_{\rm anc}\gets\Call{EncodeAnchor}{I_0}$; $P\gets[(\widehat Z_0,A_0,m_0)]$
\State $(H,\mathcal M^S,\mathcal M^L)\gets\mathcal U(P,z_{\rm anc})$
\For{$j=1,\ldots,J-1$}
    \State $h\gets\Call{LastLatent}{H}$
    \State $\widehat\Delta_j\gets\mathrm{MT}_\phi(H,A_j,\mathcal M^S,\mathcal M^L;K_j,m_j)$ \Comment{Once per chunk}
    \State $x_0\sim\mathcal N(0,I)$ with shape $24\times K_j\times H_z\times W_z$
    \For{$i=0,\ldots,N-1$}
        \State $t_i\gets1-\sigma_i$, $s\gets\sigma_i$
        \State $v_{\rm base}\gets f_{\theta_0,\eta}(x_i,t_i,H,A_j,\mathcal M^S,\mathcal M^L;C,m_j)$
        \State $W\gets x_i+s\,v_{\rm base}$ \Comment{Clean estimate of the target chunk}
        \State $d\gets\mathcal D_h(W)=(W_1-h,W_2-W_1,\ldots,W_{K_j}-W_{K_j-1})$
        \State $r\gets d-\widehat\Delta_j$
        \State $g\gets(r_1-r_2,\ldots,r_{K_j-1}-r_{K_j},r_{K_j})$
        \State $U\gets[\operatorname{RMS}_{\rm ch}(r),\operatorname{mean}_{\rm ch}|d|,\operatorname{mean}_{\rm ch}|\widehat\Delta_j|,s\mathbf 1]$
        \State $\alpha\gets\alpha_{\max}\tanh G_\psi(U)$
        \State $v_{\rm corr}\gets v_{\rm base}-s\,\alpha\odot g$
        \State $x_{i+1}\gets x_i+(\sigma_i-\sigma_{i+1})v_{\rm corr}$ \Comment{Native Euler update}
    \EndFor
    \State $\widehat Z_j\gets x_N$
    \State $P\gets P\mathbin{\Vert}[(\widehat Z_j,A_j,m_j)]$ \Comment{Commit completed chunk and metadata}
    \State $(H,\mathcal M^S,\mathcal M^L)\gets\mathcal U(P,z_{\rm anc})$
\EndFor
\State \Return $\widehat V\gets\Call{NativeDecodeAndAssemble}{I_0,\{\widehat Z_j\}_{j=0}^{J-1}}$
\end{algorithmic}
\end{algorithm}

\noindent\textsc{NativeH3} uses the initial-image-conditioned H3 sampler with the aligned trajectory; \textsc{EncodeAnchor} uses the frozen H3-VisualVAE. The committed prefix $P$ retains completed latent chunks and their aligned trajectory metadata. At each boundary, $\mathcal U$ selects the latest five chunks for dense context, the latest 15 latent positions for H1, and the pre-dense archive plus anchor for H2, following the rules above. After the first chunk, H2 contains only the anchor; unused positions are masked. Prefix storage grows with the rollout, while the token budgets exposed to the readers stay fixed. The banks and the MT forecast remain fixed inside the denoising loop.

\paragraph{Execution-state alignment.}
Within each standard chunk, the 17 state rows are grouped in temporal order as $(0)$, $(1,2,3,4)$, $(5,6,7,8)$, $(9,10,11,12)$, and $(13,14,15,16)$, corresponding to the five latent positions. Each row concatenates 100 state values, their 100 validity indicators, 18 relative-pose features, and their 18 validity indicators. The first group is padded with three all-zero rows, including zero validity masks; each four-row group is flattened in order to 944 dimensions. The two-position tail uses only the first two groups. MT uses its own action projection with the same grouping, normalization, and relative-coordinate reference as H3; the reference is not reset when the history window advances.

The algorithm operates on valid target positions: $K_j=5$ for a standard chunk aligned with 17 execution states, and $K_j=2$ for a tail aligned with five valid states. Action masks exclude padded state rows. H3 returns the unpatchified target-video velocity; residual, gradient, and correction arithmetic use FP32, and $\alpha$ broadcasts across latent channels. All learned parameters remain fixed during inference. The final helper preserves H3's native chunk assembly and VAE decoding.

\ifdefined\whitepapertablesloaded \fi
\let\whitepapertablesloaded\relax
\definecolor{ewgreen}{HTML}{660874}
\definecolor{ewgreenink}{HTML}{660874}
\definecolor{ewgreenpale}{HTML}{EFE4F2}
\definecolor{ewbaseline}{HTML}{B3A9BA}
\definecolor{ewgraypale}{HTML}{ECE9EE}
\definecolor{ewheader}{HTML}{F6F1F7}
\newcommand{\ewmodel}[1]{\textcolor{ewgreenink}{\textbf{#1}}}
\newcommand{\ewheadercell}[1]{\colorbox{ewheader}{\textbf{#1}}}
\newcommand{\ewbest}[1]{\colorbox{ewgreenpale}{\ewmodel{#1}}}
\newcommand{\ewbestbase}[1]{\colorbox{ewgraypale}{\textbf{#1}}}
\newcommand{\ewvalue}[1]{\textcolor{ewgreenink}{#1}}
\newcommand{\ewbar}[3]{\makebox[3.0em][l]{\textcolor{#2}{\rule[0.14ex]{#1em}{0.75ex}}}\hspace{0.15em}\makebox[3.15em][r]{#3}}

\subsection{Comparative Evaluation}
\label{sec:comparative_evaluation}

\begin{figure}[!htbp]
    \centering
    \includegraphics[width=\linewidth,trim=52bp 365bp 52bp 48bp,clip]{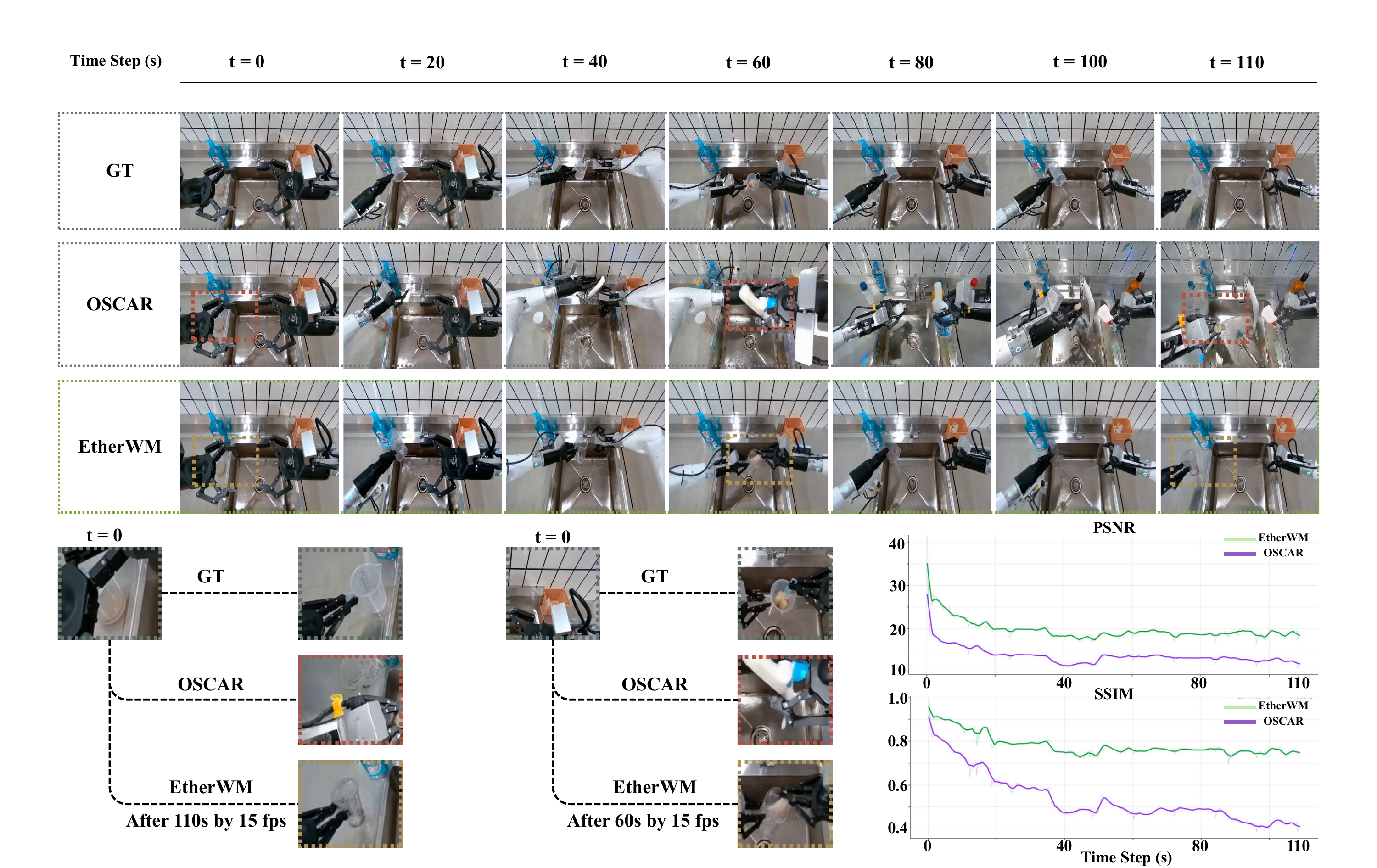}\par\smallskip
    \includegraphics[width=\linewidth]{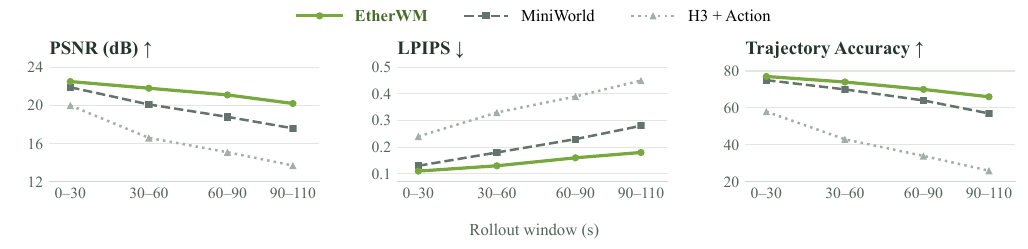}
    \caption{\textbf{Minute-scale prediction.} Top: one 110-second episode comparing EtherWM with OSCAR-2B; Fig.~\ref{fig:long_rollout_details} enlarges the interactions. Bottom: PSNR, LPIPS, and Trajectory Accuracy for EtherWM, MiniWorld, and H3 + Action on the same 200 held-out episodes (100 DROID and 100 AgiBot). Each point summarizes its indicated time window.}
    \label{fig:oscar_long_horizon}
\end{figure}

\paragraph{Minute-scale rollouts.}
\enspace On 8,654 held-out DROID and AgiBot episodes with recorded execution trajectories, EtherWM achieves 21.98\,dB PSNR, 0.802 SSIM, 0.096 LPIPS, 98.0435 FVD, and 63.51 Trajectory Accuracy. Figure~\ref{fig:oscar_long_horizon} evaluates 200 episodes (100 per dataset) covering a complete 110 seconds without real-video resets; Sec.~\ref{sec:supp_temporal_metrics} gives the window protocol. On 50 matched episodes, EtherWM passes both visible-action-state and temporal-interaction checks on 72\% of episodes versus MiniWorld's 42\% (Sec.~\ref{sec:temporal_action_interaction}).

\paragraph{WorldArena comparison.}
\enspace EtherWM leads on five of seven metrics on RoboTwin 2.0~\cite{robotwin2,shang2026worldarena}. EtherWM attains an Action Following score of 12.35, which measures output diversity across different instructions and is 2.35 times the strongest baseline (IRASim, 5.26). Table~\ref{tab:worldarena_main} gives all seven scores and the strongest baseline on each metric. Sec.~\ref{sec:supp_action_transfer} gives the complete per-model scores and assessment protocol.

\par\smallskip\noindent
\begin{minipage}{\columnwidth}
    \centering
    \captionof{table}{\textbf{WorldArena on RoboTwin 2.0.} All scores are normalized to [0,1] by WorldArena and are reported after multiplication by 100; higher is better.}
    \label{tab:worldarena_main}
    \small
    \setlength{\tabcolsep}{3pt}
    \renewcommand{\arraystretch}{1.13}
    \begin{tabular*}{\linewidth}{@{\extracolsep{\fill}}lrr@{}}
        \toprule
        Metric & EtherWM & Best baseline \\
        \midrule
        Trajectory Acc. & \ewbest{67.38} & 64.36 (BWM) \\
        Action Following & \ewbest{12.35} & 5.26 (IRASim) \\
        Instruction Following & \ewbest{84.62} & 82.48 (BWM) \\
        Interaction Quality & \ewbest{76.83} & 73.76 (BWM) \\
        Photometric Consistency & \ewbest{57.21} & 35.28 (Cosmos) \\
        Depth Acc. & 97.19 & \ewbestbase{97.56} (BWM) \\
        Semantic Alignment & 89.54 & \ewbestbase{90.59} (BWM) \\
        \bottomrule
    \end{tabular*}
\end{minipage}\par\smallskip

\paragraph{WorldOracle-Core and WorldOracle-Long.}
\enspace On AgiBot G2, EtherWM achieves the highest reported single-view scores on both Core and Long (Figure~\ref{fig:worldoracle_core}). Its lead over Pelican-Sim~2.0 grows from \textbf{3.06 points} over the first 30 seconds (\textbf{81.79} vs.\ 78.73) to \textbf{4.66 points} over complete episodes (\textbf{74.40} vs.\ 69.74).

\par\medskip\noindent
\begin{minipage}{\columnwidth}
\noindent\textbf{Cross-episode action transfer.}
\label{sec:action_transfer}
Each source--recipient pair shares a fixed camera view and consistent coordinate conventions. The receiving image supplies scene context; the source execution trajectory supplies motion. We score generated gripper tracks against source ground-truth tracks in image space under this shared view. Source object trajectories are not ground truth for receiving-scene dynamics. All methods use the same 8,654 pairs, tracking, alignment, and scoring. EtherWM drops from 63.51 to 61.02 after transfer, a 2.49-point decrease versus MiniWorld's 18.67 (Table~\ref{tab:transfer_main}). Figure~\ref{fig:action_transfer_example} illustrates receiving context and source motion.

\par\smallskip
    \centering
    \captionof{table}{\textbf{Cross-episode action transfer.} Trajectory Accuracy on 8,654 fixed-camera pairs: receiving scene, source motion, and source gripper-track reference. Drop is matched minus transferred score.}
    \label{tab:transfer_main}
        \small
    \setlength{\tabcolsep}{3pt}
    \renewcommand{\arraystretch}{1.13}
    \begin{tabular*}{\linewidth}{@{\extracolsep{\fill}}lrrr@{}}
        \toprule
        Model & Matched $\uparrow$ & Transfer $\uparrow$ & Drop $\downarrow$ \\
        \midrule
        EtherWM & \ewbest{63.51} & \ewbest{61.02} & \ewbest{2.49} \\
        MiniWorld & 62.32 & 43.65 & 18.67 \\
        OSCAR & 59.66 & 17.53 & 42.13 \\
        Ctrl-World & 58.73 & 10.02 & 48.71 \\
        \bottomrule
    \end{tabular*}
\end{minipage}\par\smallskip

In the final 90--110-second window, EtherWM retains 20.2\,dB PSNR, 0.18 LPIPS, and 66.0 Trajectory Accuracy, versus MiniWorld's 17.6\,dB, 0.28, and 57.0. The PSNR and trajectory-score gaps widen from 0.6\,dB and two points in the first window to 2.6\,dB and nine points in the last. Figure~\ref{fig:long_rollout_details} enlarges the cup and gripper--object interactions; Fig.~\ref{fig:supp_single_rollout_curves} gives the single-episode PSNR/SSIM curves for EtherWM and OSCAR-2B~\cite{oscar2b}.

\par\smallskip\noindent
\begin{minipage}{\columnwidth}
    \centering
    \includegraphics[width=\linewidth,trim=56bp 12bp 555bp 545bp,clip]{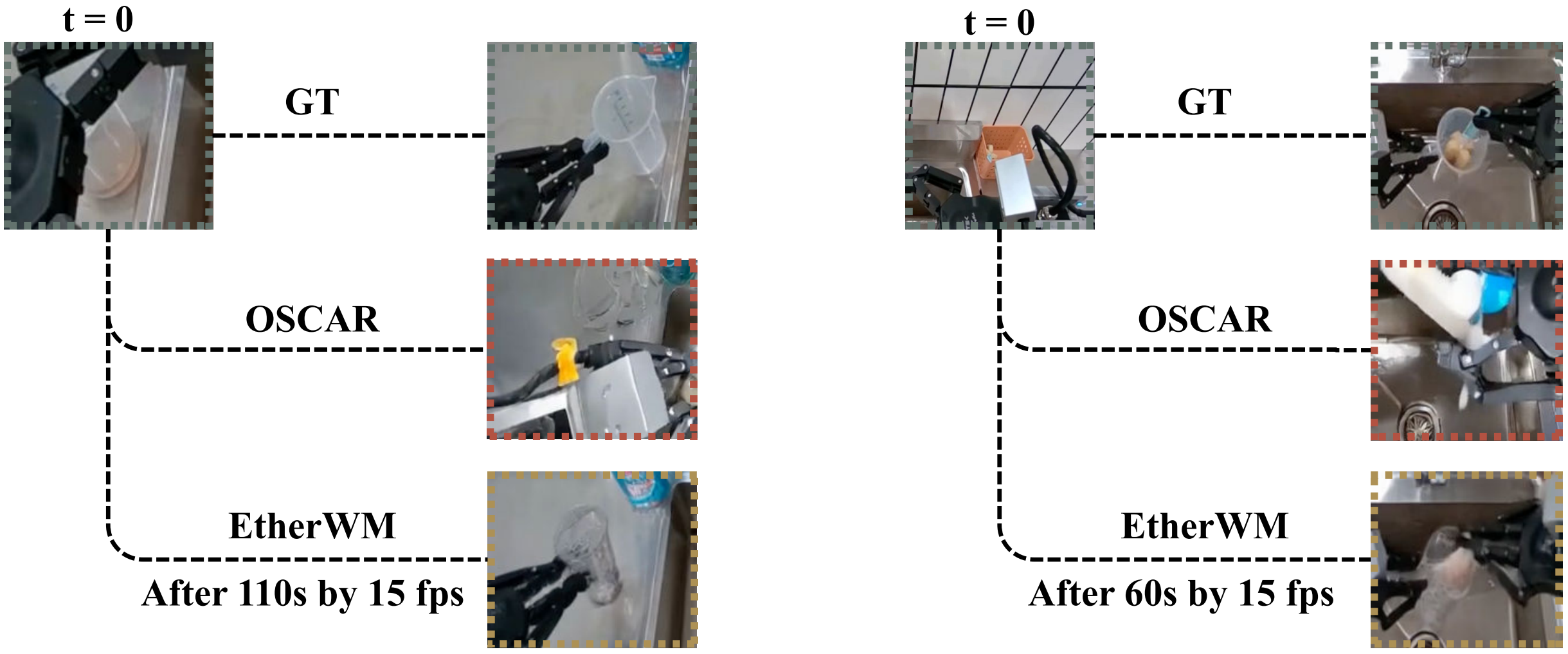}
    \captionof{figure}{\textbf{Enlarged regions from Fig.~\ref{fig:oscar_long_horizon}.} Left: the cup at 110 seconds. Right: the gripper--object interaction at 60 seconds. Each panel links the initial view to the corresponding region in the reference and both predictions.}
    \label{fig:long_rollout_details}
\end{minipage}\par\smallskip

\par\smallskip\noindent
\begin{minipage}{\columnwidth}
\par\smallskip
    \centering
    \includegraphics[width=\linewidth,trim=141bp 211bp 611bp 1039bp,clip]{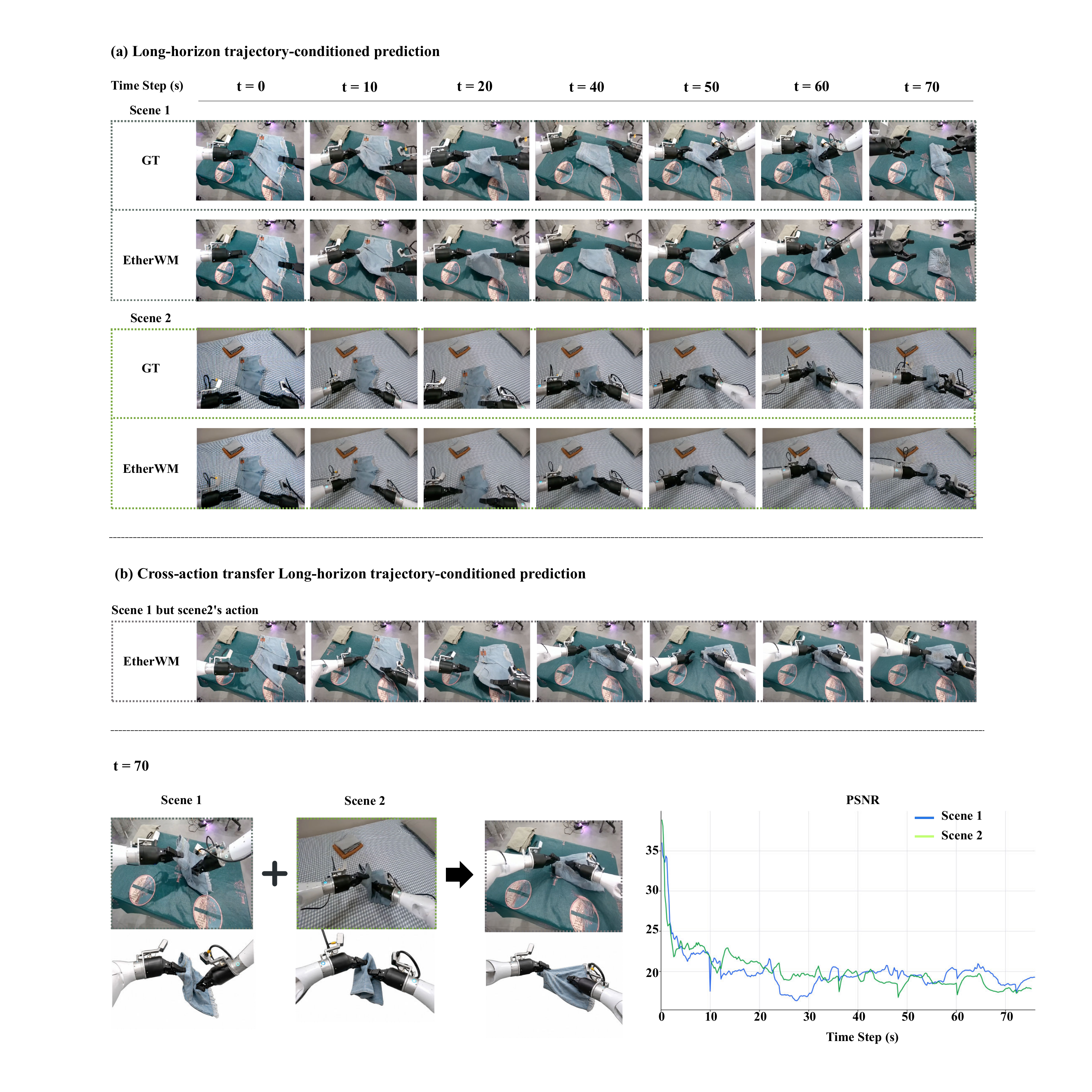}
    \captionof{figure}{\textbf{Transferring a recorded trajectory.} The left and middle panels show the receiving and source scenes at 70 seconds. The right panel shows EtherWM following the source trajectory in the receiving scene.}
    \label{fig:action_transfer_example}
\end{minipage}\par\smallskip

In a frame-wise evaluation on 500 DROID transfer episodes, EtherWM scores 8.31 for scene and object plausibility, 9.32 for robot structure, and 7.31 for interaction plausibility on a 0--10 scale. The per-model scores and assessment protocol are given in Sec.~\ref{sec:supp_action_transfer}.

\subsubsection{Long-Horizon Prediction}
\label{sec:supp_long_horizon}
\label{sec:supp_quantitative}

\paragraph{Offline video supplement.}
Additional qualitative comparisons are included in the accompanying offline supplementary package. After extracting the complete archive, open \nolinkurl{EtherWM_offline_supplementary/index.html} in a desktop browser. The viewer provides comparison videos, paper figures, and playback controls without requiring an internet connection or a local server. The Viewing Guide explains playback synchronization and how to interpret the curve annotations.

\subsection{Matched-Trajectory Comparison}
\label{sec:supp_matched_comparison}

The complete matched-trajectory comparison places the aggregate scores in Sec.~\ref{sec:comparative_evaluation} alongside the three baselines. All methods receive the same initial views and recorded execution trajectories. EtherWM leads across the five metrics, but its 1.19-point Trajectory Accuracy advantage over MiniWorld is smaller than the 17.37-point difference under cross-episode transfer (Table~\ref{tab:transfer_main}). This comparison separates prediction for recorded scene--trajectory pairs from the transfer setting examined in Sec.~\ref{sec:supp_action_transfer}.

\par\smallskip\noindent
\begin{minipage}{\linewidth}
\centering
\captionof{table}{\textbf{Matched-trajectory comparison.} All methods use the same 8,654 held-out DROID and AgiBot episodes, initial views, recorded execution trajectories, and evaluation horizons. Trajectory Accuracy (TA) is a continuous score on a 0--100 scale. Green highlights EtherWM; gray highlights the strongest baseline.}
\label{tab:supp_matched_comparison}
\small
\setlength{\tabcolsep}{6pt}
\renewcommand{\arraystretch}{1.15}
\begin{tabular*}{\linewidth}{@{\extracolsep{\fill}}lrrrrr@{}}
\toprule
Method & PSNR (dB) $\uparrow$ & SSIM $\uparrow$ & LPIPS $\downarrow$ & FVD $\downarrow$ & TA $\uparrow$ \\
\midrule
Ctrl-World & 20.00 & 0.760 & 0.160 & 160.00 & 58.73 \\
OSCAR & 20.40 & 0.770 & 0.150 & 150.00 & 59.66 \\
MiniWorld & \ewbestbase{21.10} & \ewbestbase{0.790} & \ewbestbase{0.120} & \ewbestbase{125.00} & \ewbestbase{62.32} \\
\ewmodel{EtherWM} & \ewbest{21.98} & \ewbest{0.802} & \ewbest{0.096} & \ewbest{98.04} & \ewbest{63.51} \\
\bottomrule
\end{tabular*}
\end{minipage}\par\medskip

\subsection{Quality over Long Rollouts}
\label{sec:supp_temporal_metrics}

The time-window comparison in the lower panels of Fig.~\ref{fig:oscar_long_horizon} uses 200 held-out episodes, 100 from DROID and 100 from AgiBot, whose reference videos cover at least 110 seconds. EtherWM, MiniWorld, and H3 + Action use the same episode IDs and are evaluated over the first 110 seconds. We report PSNR, LPIPS, and Trajectory Accuracy in four elapsed-time windows: 0--30, 30--60, 60--90, and 90--110 seconds. Every window contains the same 200 episodes. Trajectory Accuracy is computed within each window; window scores are not averaged into a full-rollout score.

The lower panels of Fig.~\ref{fig:oscar_long_horizon} show that EtherWM's advantage over MiniWorld widens over time: the PSNR gap grows from 0.6 to 2.6\,dB, and the Trajectory Accuracy gap grows from two to nine points. Figure~\ref{fig:supp_single_rollout_curves} complements this aggregate comparison with PSNR and SSIM over the individual 110-second episode visualized in the upper panel of Fig.~\ref{fig:oscar_long_horizon}. Its curves connect the selected frames to the rest of that rollout.

\par\smallskip\noindent
\begin{minipage}{\linewidth}
\centering
\includegraphics[width=0.475\linewidth]{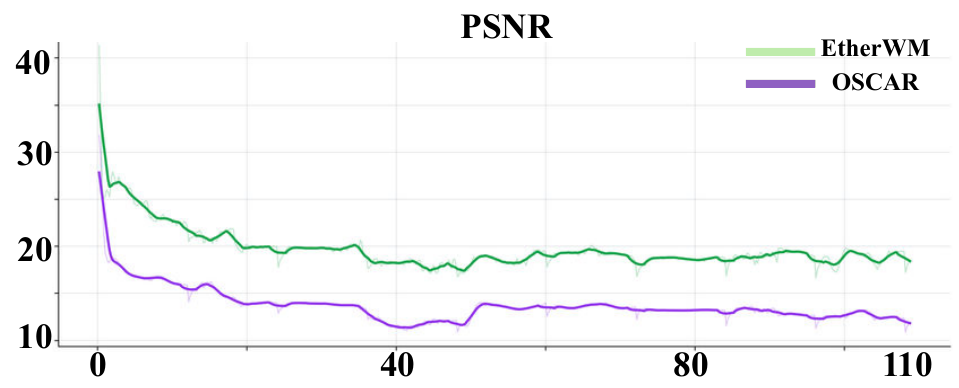}
\hfill
\includegraphics[width=0.475\linewidth]{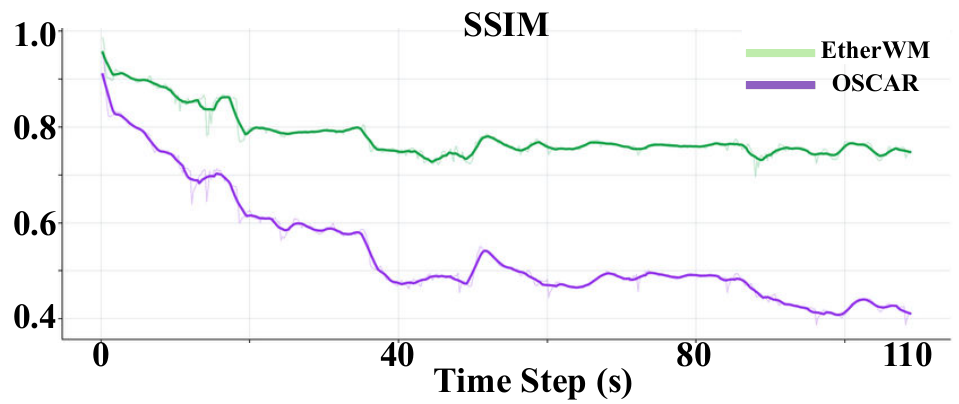}
\captionof{figure}{\textbf{PSNR and SSIM for a single 110-second rollout.} EtherWM and OSCAR-2B on the episode shown in the upper panel of Fig.~\ref{fig:oscar_long_horizon}. The lower panels of that main-paper figure report the separate 200-episode time-window comparison.}
\label{fig:supp_single_rollout_curves}
\end{minipage}\par\smallskip

\par\medskip
\paragraph{Sixty-Second DROID Comparison.}

Figure~\ref{fig:contrast_droid} compares EtherWM with Ctrl-World, OSCAR, and MiniWorld on a 60-second DROID episode. The aligned rows allow comparison with the reference at the same timestamps. The gripper--bottle interaction at 12 seconds and enlarged scene regions at 48 seconds provide two points for inspecting interaction details and scene content within the longer sequence.

\par\smallskip\noindent
\begin{minipage}{\linewidth}
\centering
    \includegraphics[width=0.90\linewidth,trim=35bp 0bp 35bp 24bp,clip]{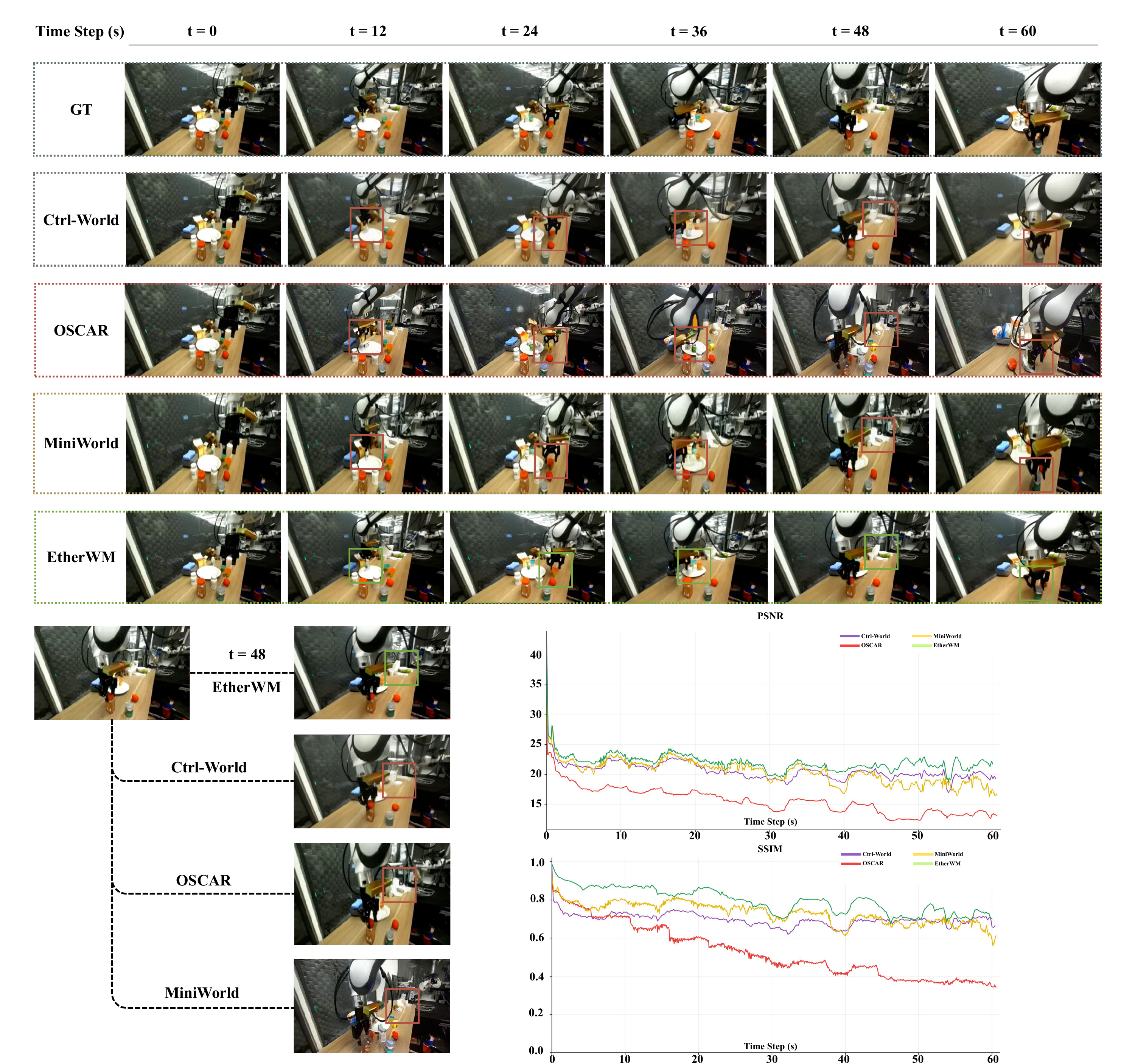}
    \captionof{figure}{\textbf{Sixty-second DROID comparison.} GT and four models, with the gripper--bottle interaction at 12 seconds, enlarged scene details at 48 seconds, and PSNR/SSIM curves over the same episode.}
    \label{fig:contrast_droid}
\end{minipage}\par\smallskip
The PSNR and SSIM curves measure each prediction against the reference frames over this same episode. They connect the selected frames to the rest of the sequence, while the lower panels of Fig.~\ref{fig:oscar_long_horizon} compare the methods across 200 long episodes.
\par\medskip

\subsection{Additional Comparative Evaluations}
\label{sec:supp_action_transfer}

\subsubsection{WorldArena Comparison}

For each initial frame, WorldArena generates three distinct instructions and averages the pairwise dissimilarity of CLIP video features. Action Following therefore measures response diversity, with larger scores indicating more distinct generated videos. Table~\ref{tab:worldarena_robotwin} compares all models with EtherWM, complementing the metric-wise summary in main-paper Table~\ref{tab:worldarena_main}. IRASim has the highest baseline Action Following score (5.26), Cosmos-Predict 2.5 (action) has the highest baseline Photometric Consistency, and BWM leads the remaining five baseline metrics. EtherWM leads on five of the seven metrics, while BWM retains higher Depth Accuracy and Semantic Alignment.

\par\smallskip\noindent
\begin{minipage}{\linewidth}
    \centering
    \captionof{table}{\textbf{WorldArena comparison on RoboTwin 2.0.} Scores are normalized to [0,1] and reported after multiplication by 100; higher is better for all metrics. Best scores are highlighted in green for EtherWM and gray for baselines.}
    \label{tab:worldarena_robotwin}
    \footnotesize
    \setlength{\tabcolsep}{3pt}
    \renewcommand{\arraystretch}{1.1}
    \resizebox{\linewidth}{!}{%
    \begin{tabular}{@{}lrrrrrrr@{}}
        \toprule
        Model & \shortstack{Trajectory\\Accuracy} & \shortstack{Action Following} & \shortstack{Instruction\\Following} & \shortstack{Interaction\\Quality} & \shortstack{Photometric\\Consistency} & \shortstack{Depth\\Accuracy} & \shortstack{Semantic\\Alignment} \\
        \midrule
        Genie Envisioner & 6.79 & 1.09 & 20.28 & 20.52 & 20.06 & 86.63 & 85.44 \\
        Cosmos-Predict 2.5 (action) & 29.45 & 1.33 & 58.40 & 55.00 & 35.28 & 88.62 & 88.79 \\
        IRASim & 36.39 & 5.26 & 66.04 & 56.56 & 35.22 & 93.12 & 88.49 \\
        Ctrl-World & 47.66 & 2.10 & 72.72 & 62.12 & 17.29 & 93.00 & 89.12 \\
        BWM & 64.36 & 3.42 & 82.48 & 73.76 & 28.71 & \ewbestbase{97.56} & \ewbestbase{90.59} \\
        \ewmodel{EtherWM} & \ewbest{67.38} & \ewbest{12.35} & \ewbest{84.62} & \ewbest{76.83} & \ewbest{57.21} & \ewvalue{97.19} & \ewvalue{89.54} \\
        \bottomrule
    \end{tabular}%
    }
\end{minipage}\par\medskip

\subsubsection{WorldOracle-Core and WorldOracle-Long on AgiBot G2}
\label{sec:worldoracle_core}
WorldOracle~\cite{worldoracle} compares predictions with real executions from the same initial observation and action sequence. Physical state correctness accounts for most of EtherWM's advantage over Pelican-Sim~2.0. The gap widens from 11.29 points on Core (95.05 vs.\ 83.76) to \textbf{17.68 points} on Long (86.59 vs.\ 68.91).

\par\smallskip\noindent
\begin{minipage}{\linewidth}
    \centering
    \begin{minipage}[t]{0.49\linewidth}
        \centering
        {\reportfont\small\bfseries\strut WorldOracle-Core\quad\textcolor{tsinghuapurple}{81.79}}\par\smallskip
        \includegraphics[width=\linewidth]{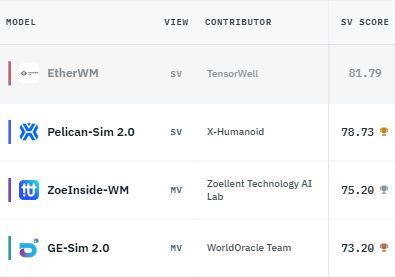}
    \end{minipage}\hfill
    \begin{minipage}[t]{0.49\linewidth}
        \centering
        {\reportfont\small\bfseries\strut WorldOracle-Long\quad\textcolor{tsinghuapurple}{74.40}}\par\smallskip
        \includegraphics[width=\linewidth]{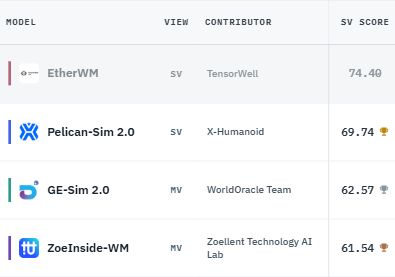}
    \end{minipage}
    \captionof{figure}{\textbf{Single-view prediction on AgiBot G2.} The four highest single-view scores for the first 30 seconds (Core) and the full episode (Long) on the \href{https://worldoracle-benchmark.github.io/leaderboard.html}{December 17, 2026 leaderboard}. The single-view score (SV) averages physical state correctness, key interaction area fidelity, and interaction spatial alignment.}
    \label{fig:worldoracle_core}
\end{minipage}\par\smallskip

\subsubsection{Frame-wise Transfer Assessment}

Cross-episode transfer changes the pairing between a scene and its conditioning trajectory. Alongside the trajectory scores in the main paper, the frame-wise assessment examines scene content, robot structure, and contact plausibility.

\par\smallskip\noindent
\begin{minipage}{\linewidth}
    \vspace{0pt}
    \centering
    \captionof{table}{\textbf{Frame-wise transfer assessment.} Qwen2.5-VL-72B scores on a 0--10 scale. Higher is better.}
    \label{tab:transfer_vlm}
    \footnotesize
    \setlength{\tabcolsep}{3pt}
    \renewcommand{\arraystretch}{1.12}
    \begin{tabular*}{\linewidth}{@{\extracolsep{\fill}}lrrr@{}}
        \toprule
        Model & \shortstack{Scene/\\object} & \shortstack{Robot\\structure} & Interaction \\
        \midrule
        Ctrl-World & 7.75 & 7.85 & 6.29 \\
        MiniWorld & 7.46 & 7.85 & 6.08 \\
        OSCAR & 6.60 & 7.08 & 5.29 \\
        \ewmodel{EtherWM} & \ewbest{8.31} & \ewbest{9.32} & \ewbest{7.31} \\
        \bottomrule
    \end{tabular*}
\end{minipage}\par\medskip
\noindent
The 500 DROID test episodes span scene complexity. Qwen2.5-VL-72B~\cite{qwen25vl} evaluates extracted frames individually, with model identities hidden and a shared prompt. Each frame receives three 0--10 scores for scene/object plausibility (appearance, shape, and spatial relations), robot structure (links, joints, and gripper topology), and interaction plausibility (contact, support, penetration, and floating objects). The prompt prohibits inferring temporal information. We manually review 50 episodes, totaling 200 videos across the four models.\par\medskip

\par\medskip\noindent
\begin{minipage}{\linewidth}
\subsubsection{Seventy-Second Prediction and Trajectory Transfer}

Figure~\ref{fig:action_follow} expands the two scenes in the main-paper transfer example. The first four rows show the reference and EtherWM prediction for each scene under its recorded trajectory. The final sequence instead conditions Scene 1 on Scene 2's trajectory.

\par\smallskip
\centering
    \includegraphics[width=0.88\linewidth,trim=136bp 480bp 145bp 50bp,clip]{sections/experiment_ACTIONFOLLOW.pdf}\par\smallskip
    \includegraphics[width=0.46\linewidth,trim=835bp 50bp 66bp 1035bp,clip]{sections/experiment_ACTIONFOLLOW.pdf}
    
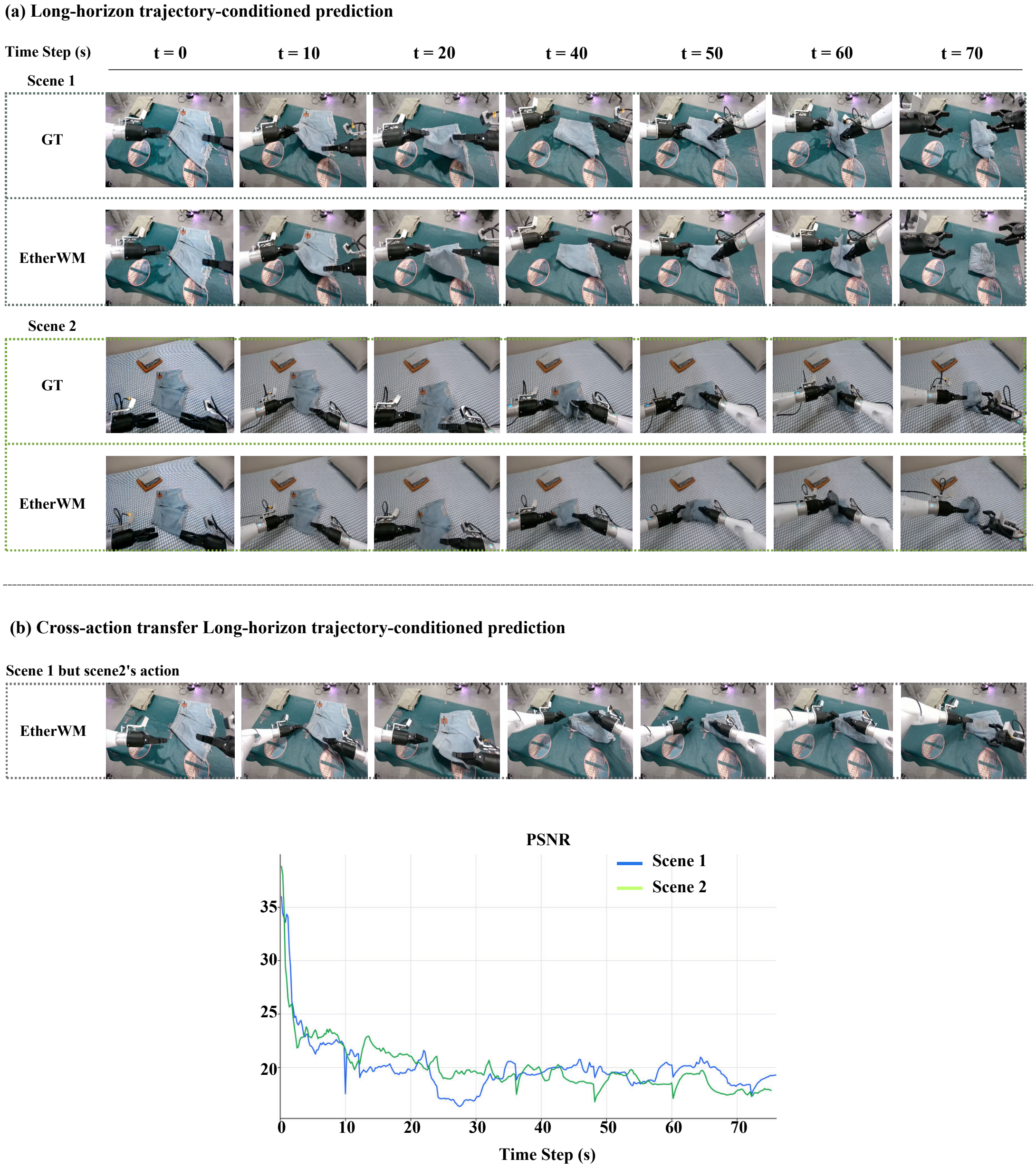
\captionof{figure}{\textbf{Seventy-second prediction and trajectory transfer.} Top: GT and EtherWM predictions in two scenes, followed by Scene 1 driven by Scene 2's trajectory. Bottom: PSNR for the original matched scene--trajectory pairs.}
    \label{fig:action_follow}
\par\smallskip
\raggedright
The transferred row combines Scene 1's visual context with Scene 2's robot motion: scene and object layout should be compared with Scene 1, and arm configurations with Scene 2 at the corresponding timestamps. The PSNR curves complement this transfer example by tracing prediction quality for the two original matched pairs over 70 seconds.
\end{minipage}\par\medskip

\par\medskip\noindent
\begin{minipage}{\linewidth}
\subsubsection{Cross-Episode Action Transfer on DROID}

Figure~\ref{fig:droid_action_transfer} compares EtherWM, OSCAR, Ctrl-World, and MiniWorld when a DROID receiving scene is conditioned on another episode's trajectory. Columns show successive rollout frames, and the red boxes identify arm--object interactions for closer comparison. The rows can be inspected at corresponding timestamps to compare the generated arm configuration and its relation to objects in the receiving scene.

\par\smallskip
\centering
    \includegraphics[width=0.90\linewidth,height=0.65\textheight,keepaspectratio]{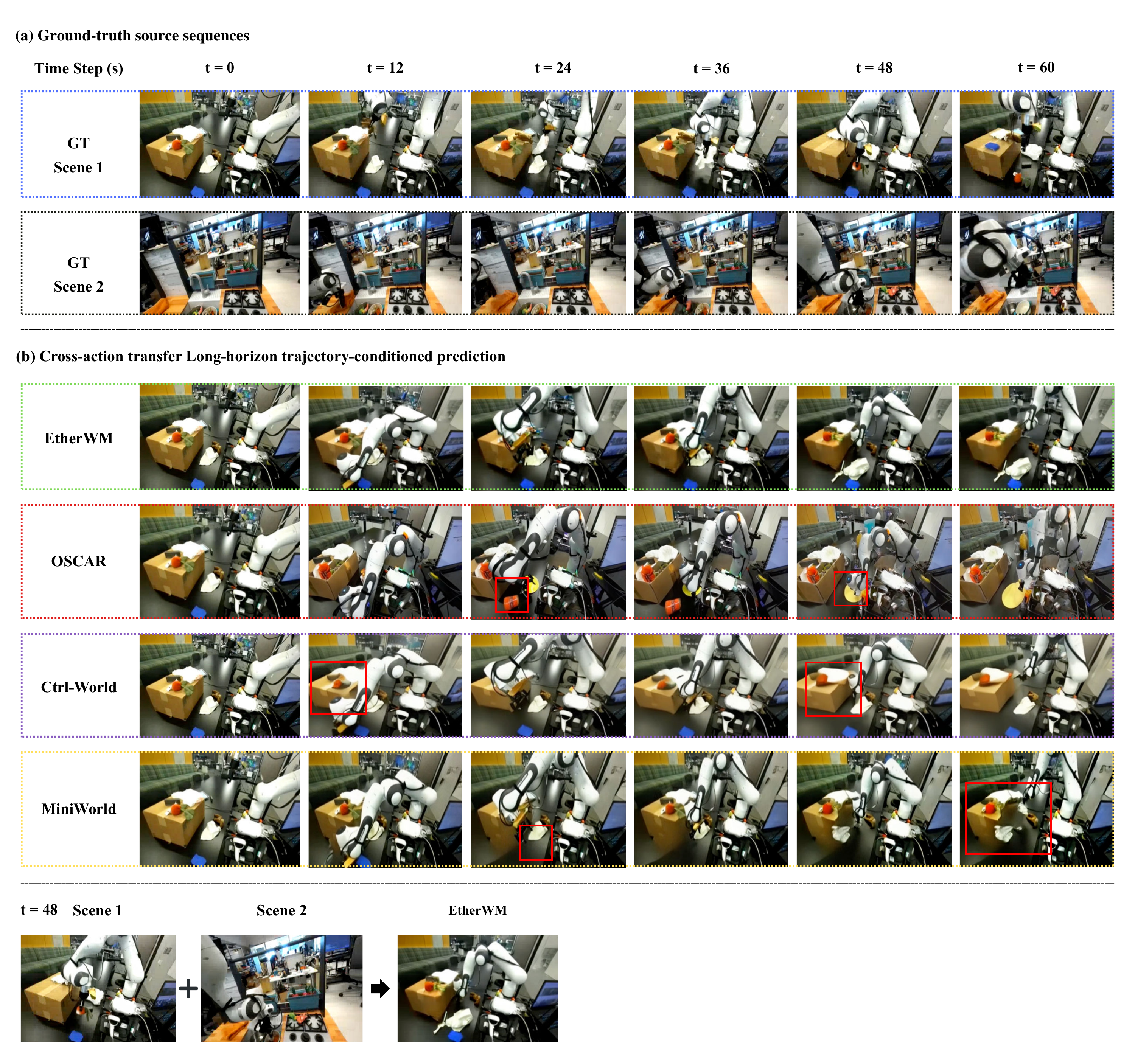}
    \captionof{figure}{\textbf{Additional cross-episode action transfer on DROID.} A receiving scene is conditioned on another episode's trajectory. Columns show rollout frames; red boxes highlight arm--object interactions.}
    \label{fig:droid_action_transfer}
\par\smallskip
\raggedright
The 48-second inset makes the recombination explicit by placing Scene 1, Scene 2, and EtherWM side by side. Retaining the receiving scene while following the source motion requires both plausible arm--object relations, assessed by the frame-wise scores above, and agreement with the source trajectory, measured by transfer Trajectory Accuracy in the main paper.
\end{minipage}\par\medskip

\par\medskip\noindent
\begin{minipage}{\linewidth}
\subsubsection{Additional Real-Robot Execution}
\label{sec:supp_real_robot}

Figure~\ref{fig:supp_real_robot} shows banana placement on a plate and apple placement in a drawer on an AgiBot Genie G1. On this platform, EtherWM and MiniWorld use the same $\pi_{0.5}$ policy and the candidate-trajectory ranking loop described in Sec.~\ref{sec:real_robot}: predicted outcomes rank the candidates, the robot executes the selected trajectory, and a new observation conditions the next decision.

\par\smallskip
\centering
\includegraphics[width=\linewidth]{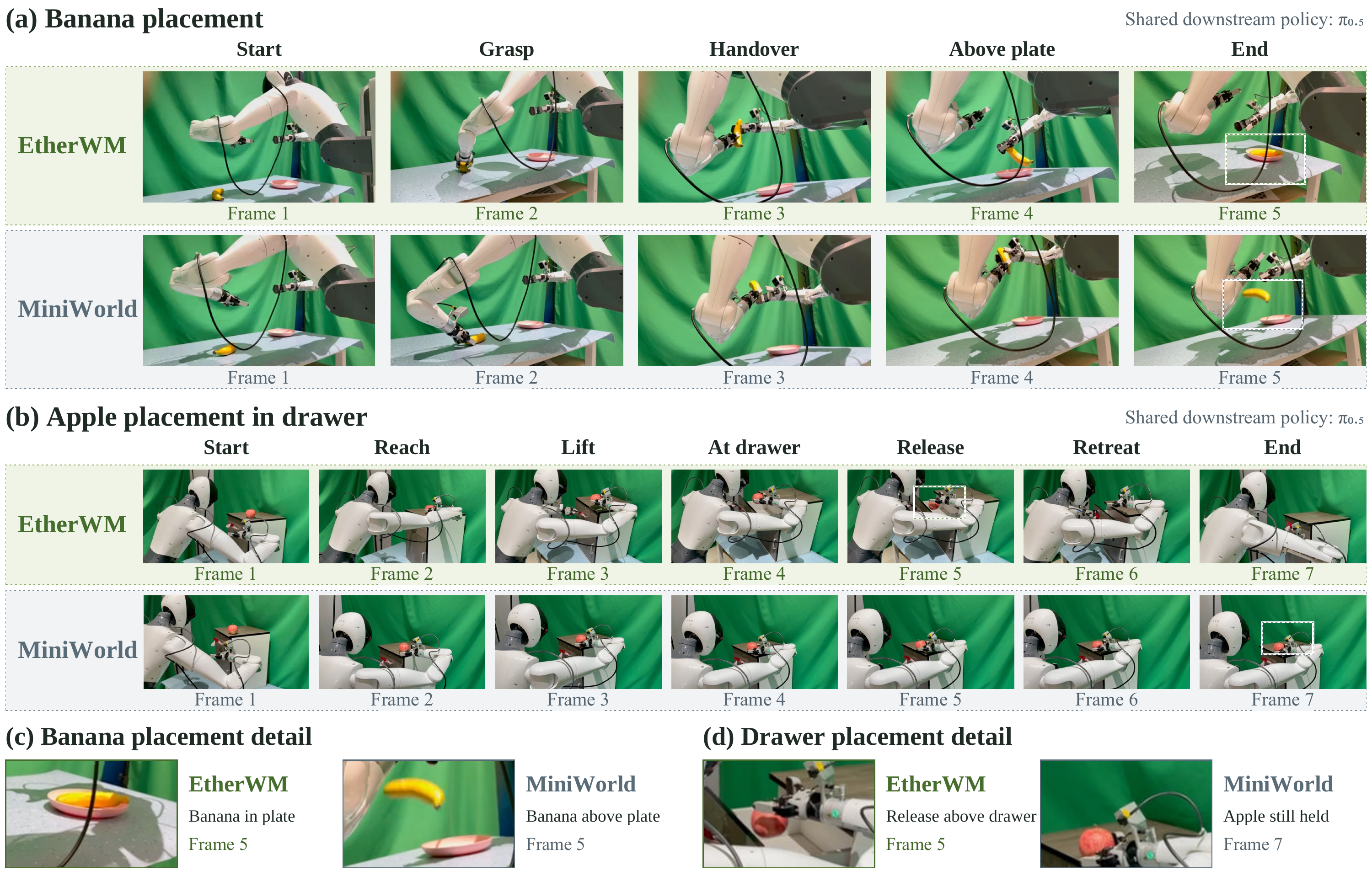}
\captionof{figure}{\textbf{Closed-loop execution on AgiBot Genie G1 with $\pi_{0.5}$.} (a) Banana placement on a plate. (b) Apple placement in a drawer. Each task shows EtherWM in the top row and MiniWorld in the bottom row. Frames run from left to right; frame numbers indicate displayed order within each run. (c,d) Close-ups of the highlighted placement regions.}
\label{fig:supp_real_robot}
\par\smallskip
\raggedright
The banana close-ups show the object resting on the plate in the EtherWM run and remaining above it in the MiniWorld run. The drawer close-ups focus on the apple and gripper near the placement region, complementing the full execution sequences above.

Table~\ref{tab:supp_real_robot_success} reports 20 banana-placement trials and 24 apple-placement trials per model. EtherWM raises success from 45.0\% to 65.0\% on banana placement and from 41.7\% to 58.3\% on apple placement, gains of 20.0 and 16.7 percentage points, respectively.

\par\medskip
\centering
\begin{minipage}{0.88\linewidth}
\centering
\captionof{table}{\textbf{AgiBot Genie G1 task success with $\pi_{0.5}$.} Entries show successes/trials (success rate).}
\label{tab:supp_real_robot_success}
\small
\setlength{\tabcolsep}{5pt}
\renewcommand{\arraystretch}{1.12}
\begin{tabular*}{\linewidth}{@{\extracolsep{\fill}}lrr@{}}
\toprule
World model & Banana placement & Apple placement in drawer \\
\midrule
MiniWorld & 9/20 (45.0\%) & 10/24 (41.7\%) \\
\ewmodel{EtherWM} & \ewbest{13/20 (65.0\%)} & \ewbest{14/24 (58.3\%)} \\
\bottomrule
\end{tabular*}
\end{minipage}\par
\end{minipage}\par\medskip

\begin{figure}[!htbp]
    \centering
    \includegraphics[width=0.97\linewidth,trim=16bp 468bp 120bp 12bp,clip]{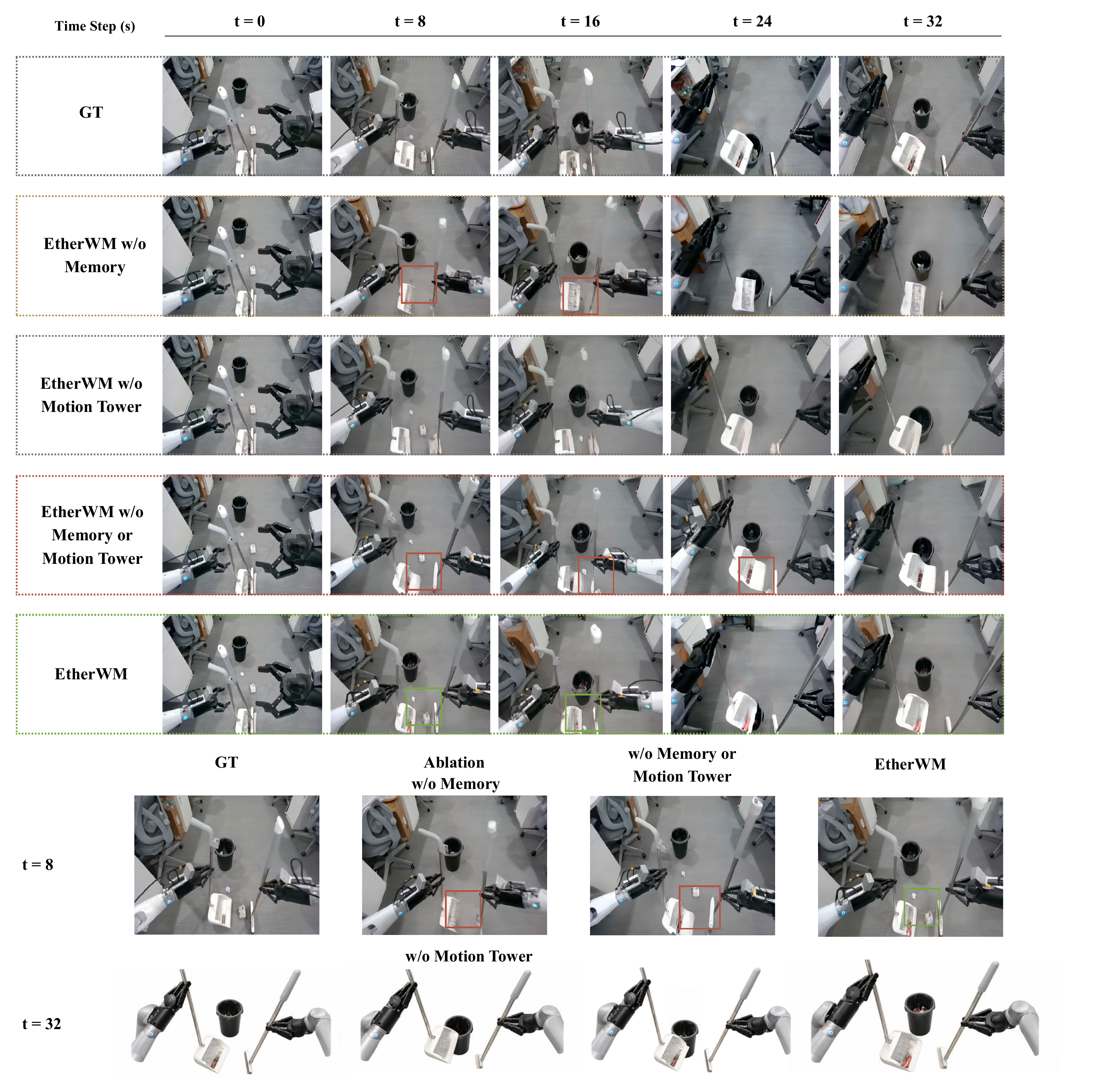}
    \caption{\textbf{Component ablations over a 32-second AgiBot rollout.} Rows compare the reference, individual and combined ablations, and the full model. Boxes highlight differences around the dustpan. Figure~\ref{fig:main_ablation_visual} enlarges two interaction details.}
    \label{fig:ablation_sequence_main}
\end{figure}

\par\smallskip\noindent
\begin{minipage}{\columnwidth}
\subsection{Ablation Studies}
\label{sec:ablation_agibot}
We ablate MT and jointly remove H1/H2 (Memory in the figures) on 500 held-out episodes, 250 per dataset. Table~\ref{tab:ablation_psnr} reports late PSNR, LPIPS, and Trajectory Accuracy. Figure~\ref{fig:ablation_sequence_main} illustrates an AgiBot rollout.

\par\smallskip
    \centering
    \captionof{table}{\textbf{Component ablations.} Late PSNR uses frames after 30\,s. Overall and early PSNR, SSIM, and paired uncertainty are reported in Sec.~\ref{sec:supp_ablation_analysis}.}
    \label{tab:ablation_psnr}
    \small
    \setlength{\tabcolsep}{4pt}
    \begin{tabular*}{\linewidth}{@{\extracolsep{\fill}}lrrr@{}}
        \toprule
        Variant & Late PSNR $\uparrow$ & LPIPS $\downarrow$ & Traj. Acc. $\uparrow$ \\
        \midrule
        H3 + Action & 15.37 & 0.31 & 45.02 \\
        w/o Motion Tower & 18.76 & 0.19 & 50.21 \\
        w/o H1 and H2 & 17.95 & 0.16 & \ewbestbase{74.89} \\
        \ewmodel{EtherWM} & \ewbest{21.26} & \ewbest{0.13} & \ewvalue{73.35} \\
        \bottomrule
    \end{tabular*}
\end{minipage}\par\smallskip

\paragraph{Effect of memory.}
Removing H1/H2 lowers late PSNR by 3.31\,dB and raises LPIPS from 0.13 to 0.16, while Trajectory Accuracy increases by 1.54 points. Figure~\ref{fig:main_ablation_visual} (top) shows the debris and dustpan at 8 seconds.

\par\smallskip\noindent
\begin{minipage}{\columnwidth}
\noindent\textbf{Effect of the Motion Tower.}
Removing the Motion Tower lowers trajectory accuracy by 23.14 points. The lower close-ups in Fig.~\ref{fig:main_ablation_visual} show the arm and tool at 32 seconds.

\par\smallskip
    \centering
    \includegraphics[width=\linewidth]{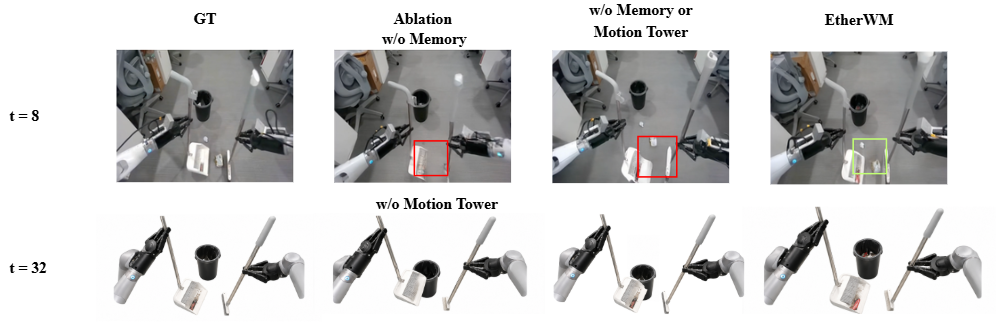}
    \captionof{figure}{\textbf{AgiBot ablation details.} The upper row shows scene content near the dustpan at 8 seconds. The lower row shows arm and tool configurations at 32 seconds. Both are from the rollout in Fig.~\ref{fig:ablation_sequence_main}.}
    \label{fig:main_ablation_visual}
\end{minipage}\par\smallskip

\subsubsection{Additional Ablation Results}
\label{sec:supp_ablation_analysis}

\paragraph{Component and Correction Ablations.}
\label{sec:supp_tf_ablation}
The component set contains 500 episodes, 250 per dataset. Correction variants retain H1/H2 and generated-prefix training, with shared initialization and training budget; separate validation uses 100 episodes, 50 per dataset.

\par\smallskip\noindent
\begin{minipage}{\linewidth}
\centering
\captionof{table}{\textbf{Additional component-ablation metrics.} Early PSNR uses frames before 30\,s. Higher is better.}
\label{tab:component_ablation}
\small
\setlength{\tabcolsep}{5pt}
\renewcommand{\arraystretch}{1.1}
\begin{tabular*}{\linewidth}{@{\extracolsep{\fill}}lrrr@{}}
\toprule
Variant & Overall PSNR & Early PSNR & SSIM \\
\midrule
H3 + Action & 18.21 & 20.56 & 0.52 \\
w/o Motion Tower & 20.51 & 22.33 & 0.73 \\
w/o H1 and H2 & 19.85 & 21.79 & 0.69 \\
\ewmodel{EtherWM} & \ewbest{21.99} & \ewbest{22.71} & \ewbest{0.79} \\
\bottomrule
\end{tabular*}
\end{minipage}\par\smallskip

H1/H2 improve early PSNR by 0.92\,dB and late PSNR by 3.31\,dB, indicating a larger visual benefit later in the rollout. Their TA difference is $-1.54$ points, with an interval spanning zero. Removing MT removes both the transition predictor and correction signal, measuring their combined contribution.

Fixed strength uses $\Delta v=-s\,\alpha_0g$, $\alpha_0=0.05$, preserving the analytic direction, noise factor, and trainable MT. Frozen MT stops MT updates after warm-up while learning the gain. The no-feedback variant continues training MT with $\mathcal L_\Delta$, but uses $\operatorname{sg}(\widehat\Delta)$ throughout the correction branch, including the residual and gate inputs. It retains the same forward correction while removing gradients through the forecast; the gain, H3 adapters, and memory modules retain their other training paths.

\par\smallskip\noindent
\begin{minipage}{\linewidth}
\centering
\captionof{table}{\textbf{Correction-mechanism ablations on the same 500 episodes.} Late PSNR uses frames after 30\,s. LPIPS and Trajectory Accuracy (TA) follow the main-paper definitions. MT supervision refers to joint training.}
\label{tab:supp_tf_ablation}
\small
\setlength{\tabcolsep}{4pt}
\renewcommand{\arraystretch}{1.1}
\begin{tabular*}{\linewidth}{@{\extracolsep{\fill}}lllrrr@{}}
\toprule
Variant & MT supervision & Correction gain & Late PSNR $\uparrow$ & LPIPS $\downarrow$ & TA $\uparrow$ \\
\midrule
Fixed strength & Transition + correction & Fixed, $\alpha_0=0.05$ & 20.60 & 0.140 & 71.83 \\
Frozen MT & None & Learned & 20.00 & 0.160 & 67.03 \\
w/o correction feedback & Transition only & Learned & 20.87 & 0.138 & 71.45 \\
\ewmodel{EtherWM} & Transition + correction & Learned & \ewbest{21.26} & \ewbest{0.130} & \ewbest{73.35} \\
\bottomrule
\end{tabular*}
\end{minipage}\par\smallskip

Compared with transition-only MT training, the full model raises late PSNR by 0.39\,dB and TA by 1.90 points while reducing LPIPS by 0.008. This comparison supports adapting the transition forecast through the correction objective. The positive late-PSNR intervals for the fixed-strength and frozen-MT contrasts provide further evidence for learned strength and continued MT adaptation.

\paragraph{Paired Statistical Analysis.}
\label{sec:supp_paired_intervals}
We use 10,000 paired, dataset-stratified episode bootstrap resamples with seed 20261114. Episodes are sampled with replacement within each dataset, retaining observed dataset counts and aggregation weights. Each sampled index is shared across compared methods and across the matched and transferred scores used to compute a transfer drop. The 2.5th and 97.5th percentiles give pointwise 95\% confidence intervals. Table~\ref{tab:supp_paired_intervals} reports the fixed-strength, frozen-MT, and memory contrasts, followed by matched and transferred TA comparisons with MiniWorld on the main 8,654-episode evaluation set.

\par\smallskip\noindent
\begin{minipage}{\linewidth}
\centering
\captionof{table}{\textbf{Paired contrasts and evaluation-episode uncertainty.} Differences follow the displayed subtraction order. $N$ counts episodes or transfer pairs. Drop is matched TA minus transferred TA; Full denotes EtherWM, and no memory removes H1/H2. TA differences are in points.}
\label{tab:supp_paired_intervals}
\small
\setlength{\tabcolsep}{5pt}
\renewcommand{\arraystretch}{1.1}
\begin{tabular*}{\linewidth}{@{\extracolsep{\fill}}llrrr@{}}
\toprule
Contrast & Metric & $N$ & Difference & 95\% CI \\
\midrule
Full $-$ fixed strength & Late PSNR (dB) & 500 & $+0.66$ & $[0.31,\,1.01]$ \\
Full $-$ frozen MT & Late PSNR (dB) & 500 & $+1.26$ & $[0.87,\,1.65]$ \\
Full $-$ no memory & TA & 500 & $-1.54$ & $[-3.29,\,0.21]$ \\
\midrule
EtherWM $-$ MiniWorld & Matched TA & 8,654 & $+1.19$ & $[0.35,\,2.03]$ \\
EtherWM $-$ MiniWorld & Transfer TA & 8,654 & $+17.37$ & $[16.63,\,18.11]$ \\
MiniWorld drop $-$ EtherWM drop & TA drop & 8,654 & $+16.18$ & $[15.34,\,17.02]$ \\
\bottomrule
\end{tabular*}
\end{minipage}\par\smallskip

\subsection{Temporal Action and Interaction Consistency}
\label{sec:temporal_action_interaction}

We complement trajectory-based evaluation with a diagnostic of whether visible robot action states and object interactions remain jointly consistent with the reference over time. The evaluation uses matched scene--trajectory pairs, for which the recorded video provides a reference for both robot states and object-state transitions.

\paragraph{Evaluation protocol.} We compare EtherWM and MiniWorld on 50 matched test episodes containing visually assessable grasp--transport--place--release sequences. Both methods receive the same initial observation and recorded execution trajectory for each episode. The assessment uses the same reference-defined target object, acting gripper, inspection timestamps, and continuous interaction windows for both methods. This allows us to check key action states at corresponding times and the persistence of object relations throughout each interaction.

\paragraph{Action and interaction criteria.} The action criterion ($A_i$) checks whether the gripper aperture state and directly observable end-effector orientation/configuration agree with the reference at the inspection timestamps. The interaction criterion ($C_i$) checks the correct target object, establishment of a grasp, sustained carrying, placement on the intended support, and release with the object remaining supported as the gripper withdraws. Continuous windows are inspected to verify that these relations persist between key frames. Each criterion receives a pass (P) when all required observations agree with the reference, a fail (F) when any required observation clearly contradicts it, and an unverifiable label (U) when no contradiction is established but at least one required observation cannot be assessed.

\paragraph{Joint consistency.} The joint label ($J_i$) is P if both $A_i$ and $C_i$ are P, F if either is F, and U otherwise. The joint verified pass rate is
\[
\frac{100}{N}\sum_{i=1}^{N}\mathbf{1}\left[A_i=\mathrm{P}\land C_i=\mathrm{P}\right],\qquad N=50.
\]
Action and interaction pass rates use the same fixed denominator. Unverifiable outputs remain in the denominator and are not credited as verified passes; their joint count is reported separately.

\paragraph{Results.} As shown in Table~\ref{tab:temporal_action_interaction}, EtherWM achieves action and interaction verified pass rates of 86\% and 78\%, compared with 62\% and 50\% for MiniWorld, corresponding to gains of 24 and 28 percentage points. The joint verified pass rate increases from 42\% to 72\%, a gain of 30 percentage points, or 15 additional episodes in which both criteria pass. Joint outcomes are unverifiable in two EtherWM episodes and three MiniWorld episodes. On this matched diagnostic subset, EtherWM achieves higher verified pass rates for visible robot action states, sustained object interactions, and their joint consistency.

\par\smallskip\noindent
\begin{minipage}{\linewidth}
\centering
\captionof{table}{\textbf{Temporal action and interaction consistency on 50 matched test episodes.} Action, Interaction, and Joint report verified-pass counts over the fixed denominator of 50, with percentages in parentheses. Joint requires both criteria to pass in the same episode. Joint U reports unverifiable joint outcomes, which remain in the denominator.}
\label{tab:temporal_action_interaction}
\small
\setlength{\tabcolsep}{5pt}
\renewcommand{\arraystretch}{1.1}
\begin{tabular*}{\linewidth}{@{\extracolsep{\fill}}lcccc@{}}
\toprule
Method & Action $\uparrow$ & Interaction $\uparrow$ & Joint $\uparrow$ & Joint U \\
\midrule
MiniWorld & \ewbestbase{31/50 (62\%)} & \ewbestbase{25/50 (50\%)} & \ewbestbase{21/50 (42\%)} & 3/50 (6\%) \\
\ewmodel{EtherWM} & \ewbest{43/50 (86\%)} & \ewbest{39/50 (78\%)} & \ewbest{36/50 (72\%)} & 2/50 (4\%) \\
\bottomrule
\end{tabular*}
\end{minipage}

\FloatBarrier
\begin{figure}[!htbp]
    \centering
    \includegraphics[width=\linewidth]{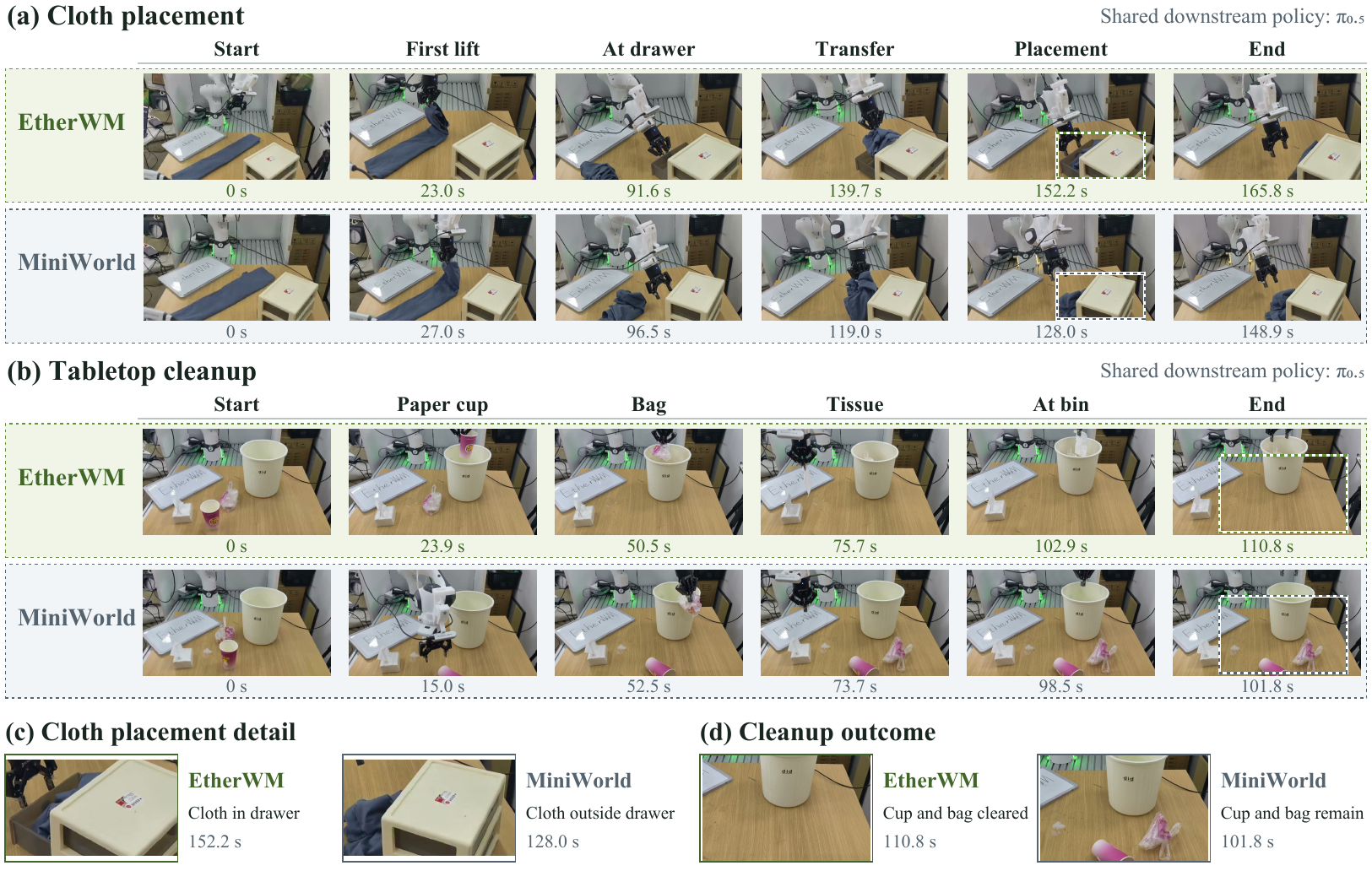}
    \caption{\textbf{Closed-loop execution on Franka with $\pi_{0.5}$.} For each task, the top row uses EtherWM and the bottom row uses MiniWorld. Columns align task stages and show the timestamps from each run. Insets compare cloth placement and the final cleanup states.}
    \label{fig:real_robot}
\end{figure}

\subsection{Real-Robot Closed-Loop Execution}
\label{sec:real_robot}
On a single-arm Franka robot, we pair the same downstream policy, $\pi_{0.5}$, with either EtherWM or MiniWorld~\cite{zhao2026miniworld}. The system ranks candidate trajectories by their predicted outcomes, executes the selected trajectory, and updates the next decision with new robot observations. Figure~\ref{fig:real_robot} shows one run per model on each task.

Table~\ref{tab:real_robot_success} summarizes 20 cloth-placement trials and 24 cleanup trials per model. EtherWM raises success by 25 percentage points on both tasks.

\par\smallskip\noindent
\begin{minipage}{\columnwidth}
    \centering
    \captionof{table}{\textbf{Franka task success with $\pi_{0.5}$.} Entries show successes/trials (success rate).}
    \label{tab:real_robot_success}
    \small
    \setlength{\tabcolsep}{3pt}
    \renewcommand{\arraystretch}{1.12}
    \begin{tabular*}{\linewidth}{@{\extracolsep{\fill}}lrr@{}}
        \toprule
        World model & Cloth placement & Tabletop cleanup \\
        \midrule
        MiniWorld & 7/20 (35.0\%) & 8/24 (33.3\%) \\
        \ewmodel{EtherWM} & \ewbest{12/20 (60.0\%)} & \ewbest{14/24 (58.3\%)} \\
        \bottomrule
    \end{tabular*}
\end{minipage}\par\smallskip

The close-ups in Fig.~\ref{fig:real_robot} show the cloth inside the drawer with EtherWM and outside it with MiniWorld. In the cleanup example, EtherWM clears the cup and bag, while both remain on the table in the MiniWorld run.
Additional closed-loop executions for banana and apple placement on an AgiBot Genie G1 are shown in Sec.~\ref{sec:supp_real_robot}.
\FloatBarrier


\section{Conclusion}
EtherWM adapts a large pretrained video model to minute-scale robot world modeling through explicit transition prediction, learned flow correction, and persistent interaction context. Corrected flow matching couples the Motion Tower to H3's trainable adapters while keeping the 33B backbone frozen. On complete 110-second rollouts, EtherWM preserves stronger visual fidelity and trajectory following as the horizon grows. Cross-episode transfer, component ablations, and closed-loop robot trials further examine its action following and downstream utility.

\FloatBarrier
{\small
\bibliographystyle{plainnat}
\bibliography{EtherWM_references}
}

\end{document}